\documentclass{fairmeta}

\usepackage{times}
\usepackage{amsmath}
\usepackage{amssymb}
\usepackage{xspace}
\usepackage{array}
\usepackage{colortbl}
\usepackage{longtable}
\usepackage{pifont}
\usepackage{wrapfig}
\usepackage{etoolbox}
\makeatletter
\patchcmd{\WF@putfigmaybe}{\lower\intextsep}{\lower\z@}{}{\PackageWarning{main}{wrapfig patch failed}}
\makeatother
\usepackage{needspace}
\usepackage{tikz}
\usetikzlibrary{arrows.meta,positioning,fit,calc,backgrounds,shapes.misc}


\crefname{table}{Tab.}{Tabs.}
\Crefname{table}{Table}{Tables}
\crefname{figure}{Fig.}{Figs.}
\Crefname{figure}{Figure}{Figures}
\crefname{section}{Sec.}{Secs.}
\Crefname{section}{Section}{Sections}
\crefname{equation}{Eq.}{Eqs.}

\definecolor{plmteal}{HTML}{D1E2DD}   
\definecolor{plmgray}{HTML}{F3F3F3}   
\definecolor{plmtealdark}{HTML}{005953}
\definecolor{moeneutral}{HTML}{969696}

\newcommand{\methodname}{\textup{\textsc{AnyContrast}}}   
\newcommand{\method}{\mbox{\methodname}\xspace}
\newcommand{\ours}{\mbox{\methodname-A3B}\xspace}

\newcommand{\eg}{e.g.\@\xspace}

\newcommand{\vs}{vs.\@\xspace}

\newcommand{\todo}[1]{}
\newcommand{\xc}[1]{}
\DeclareMathOperator{\sg}{sg}

\title{\method{}: Representing Anything with General-Purpose Contrastive Supervision}

\author[2,*]{Xuanming~Cui}
\author[1]{Shlok~Kumar~Mishra}
\author[1]{Wentao~Bao}
\author[1]{Aashu~Singh}
\author[1]{Zihao~Wang}
\author[1]{Xiangjun~Fan}
\author[1]{Jun~Xiao}
\author[2,\dagger]{Ser-Nam~Lim}
\author[1,\dagger]{Jianpeng~Cheng}

\affiliation[1]{AI at Meta}
\affiliation[2]{University of Central Florida}

\contribution[*]{Work done at Meta}
\contribution[\dagger]{Equal advising}

\abstract{
Recent Universal Multimodal Embedding (UME) models have extended representation learning to diverse, instruction-following retrieval tasks. However, existing models still behave like specialists: they rely on a fixed instruction per task and perform well on certain benchmarks and instructions while lagging on others. We introduce \method{}, a general-purpose Mixture-of-Experts (MoE) embedder that, following the instruction of each task, unifies bi-encoder retrieval and Jev-style decision making (choosing among options listed in the prompt). Since tasks vary widely in label structure and in-batch false-negative rates, a single loss with uniform negative sampling is poorly suited to unified training; our task-dependent contrastive learning adapts both the loss and the negative sampling to each task's label structure. Trained on only 38M samples, \method{} achieves state-of-the-art or competitive results across a broad suite of benchmarks, including multimodal and text retrieval (MMEB-V2, MMEB-V3, MTEB, MVEB, RTEB, MRMR), world-model, vision-language-action (VLA) and fine-grained visual tasks (such as object-intervention, robot-episode and masklet retrieval), and Jev-style decision making (JEVBench, MMLU-Pro, MMMU-Pro).
}
\date{November 29, 2026}

\begin{document}

\maketitle
\begin{figure}[!ht]
  \centering
  \includegraphics[width=0.94\textwidth]{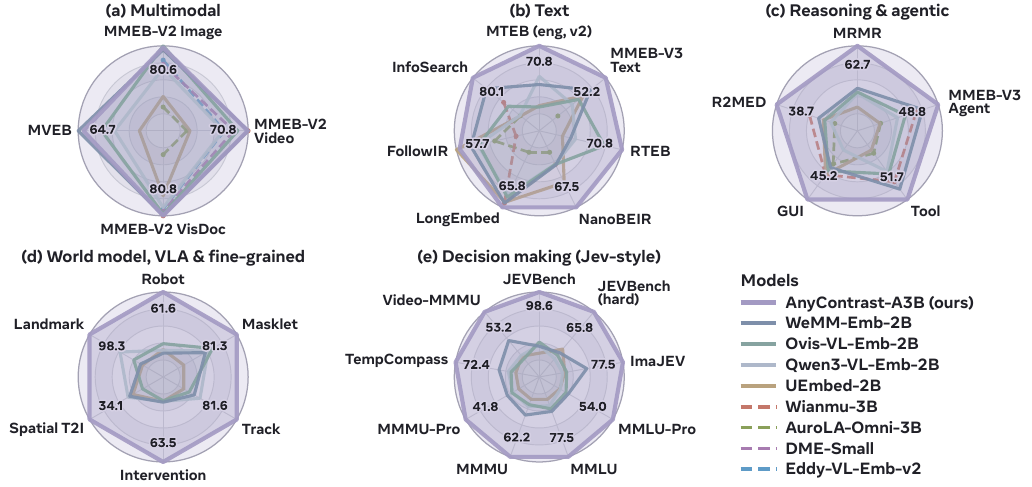}
  \caption{\ours across task families, compared with recent state-of-the-art embedders. Dashed lines: models with self-reported results. \method{} achieves superior performance on a wide variety of tasks.}
  \label{fig:teaser}
\end{figure}

\section{Introduction}
\label{sec:intro}

\begin{table*}[t]
\scriptsize
\centering
\setlength{\tabcolsep}{4pt}
\caption{\textbf{Results across benchmark suites for models with about 2--3B active parameters}. Avg: mean over MMEB-V2 to MRMR. Marks: \textsuperscript{S} self-reported, \textsuperscript{O} official leaderboard, \textsuperscript{P} paper, \textsuperscript{H} our evaluation; other marks: Sec.~\ref{sec:supp_protocol}. All sizes: \cref{tab:supp_overview,tab:supp_mmeb_v2}.}
\vspace{-8pt}
\resizebox{\textwidth}{!}{%
\begin{tabular}{lccccccccccc}
\toprule
\multirow{2}{*}{\textbf{Model}} & \textbf{Act.} & \textbf{MMEB-V2} & \multicolumn{2}{c}{\textbf{MMEB-V3}\textsuperscript{H}} & \textbf{MTEB}\textsuperscript{H} & \textbf{RTEB}\textsuperscript{H} & \textbf{MVEB} & \textbf{MRMR}\textsuperscript{H} & \textbf{MMLU-Pro}\textsuperscript{H} & \textbf{MMMU-Pro}\textsuperscript{H} & \multirow{2}{*}{\textbf{Avg}} \\
\cmidrule(lr){4-5}
 & \textbf{(B)} & (78) & Text (53) & Agent (47) & (41) & (17) & (19) & (11) & & & \\
\midrule
\rowcolor{plmgray}\multicolumn{12}{l}{\textbf{\textit{Trained only on public MMEB training data}}} \\
\hspace{1em}MMEmb-R1-2B & 2.1 & 68.3\textsuperscript{P} & -- & -- & -- & -- & -- & -- & -- & -- & -- \\
\hspace{1em}RIME-2B & 2.2 & 64.01\textsuperscript{S} & -- & -- & -- & -- & -- & 41.45 & -- & -- & -- \\
\hspace{1em}UME-R1-2B & 2.2 & 61.26\textsuperscript{S$\ast$} & -- & -- & -- & -- & 51.50\textsuperscript{O} & 40.03 & -- & -- & -- \\
\hspace{1em}VLM2Vec-V2-2B & 2.2 & 59.01\textsuperscript{O$\ast$} & 25.75 & -- & 51.33 & 36.81 & 44.87\textsuperscript{O} & 28.09 & 12.57 & n/a & -- \\
\hspace{1em}BToks-2B (paper)\textsuperscript{$\circ$} & 2.2 & 59.0\textsuperscript{P} & -- & -- & -- & -- & -- & -- & -- & -- & -- \\
\hspace{1em}MoEMB-A3B\textsuperscript{$\dagger$} & 3.1 & 70.71\textsuperscript{H} & 42.49 & 36.85 & 64.66 & 62.66 & 54.67\textsuperscript{H} & 40.74 & \underline{52.73} & \underline{39.72} & 53.25 \\
\rowcolor{plmgray}\multicolumn{12}{l}{\textbf{\textit{Trained with external data}}} \\
\hspace{1em}WeMM-Emb-2B & 2.2 & \underline{77.94}\textsuperscript{S} & \underline{46.78} & \underline{45.45} & 66.73 & 59.96 & \textbf{64.71}\textsuperscript{H} & \underline{51.86} & 23.92 & 25.27 & \underline{59.06} \\
\hspace{1em}Ovis-VL-Emb-2B & 2.0 & 77.46\textsuperscript{S} & 42.59 & 41.77 & 64.36 & \underline{67.05} & 60.49\textsuperscript{H} & 50.91 & 22.35 & 23.47 & 57.80 \\
\hspace{1em}Qwen3-VL-Emb-2B & 2.1 & 73.25\textsuperscript{S} & 40.32 & 40.10 & \underline{67.59} & 60.96 & 58.15\textsuperscript{O} & 50.54 & 18.52 & 23.08 & 55.84 \\
\hspace{1em}BToks-2B\textsuperscript{$\ddagger$} & 2.1 & 68.29\textsuperscript{S} & 34.98 & -- & 59.65 & 47.37 & -- & 43.49 & 20.27 & n/a & -- \\
\hspace{1em}UEmbed-2B (dense) & 2.2 & 66.49\textsuperscript{S} & 44.19\textsuperscript{S} & 36.34\textsuperscript{S} & 64.51 & 58.21 & 53.70\textsuperscript{H} & 47.08 & 18.17 & 20.76 & 52.93 \\
\rowcolor{plmteal}\hspace{1em}\textbf{\ours} & 3.1 & \textbf{78.17} & \textbf{52.23} & \textbf{48.82} & \textbf{70.80} & \textbf{70.81} & \underline{63.79} & \textbf{62.66} & \textbf{54.04} & \textbf{41.83} & \textbf{63.90} \\
\bottomrule
\end{tabular}}

\label{tab:overview}
\end{table*}

Embedding models map queries and candidates into a shared space where vector similarity ranks the candidates.
Earlier embedding models focused on symmetric retrieval, such as text-to-text, text-to-image or image-to-image search~\citep{ni2021sentencet5,wang2022e5,radford2021clip,zhai2023siglip}.
Recent Universal Multimodal Embedding (UME) models extend this to classification, question answering, grounding, video and visual-document retrieval, where an instruction steers the embedding~\citep{jiang2025vlm2vec,meng2025vlm2vecv2,zhang2025gme,li2026qwen3vlembedding}, and benchmarks have grown accordingly~\citep{meng2025vlm2vecv2,mmebv3,elassadi2026mveb,zhang2025mrmr}.

Despite this broader scope, existing UME models still behave like specialists: the leading models on the MMEB-V2 leaderboard lag behind on text retrieval (MTEB), reasoning-intensive retrieval (MRMR), fine-grained visual, world-model and vision-language-action (VLA) tasks, and Jev-style decision making (Tabs.~\ref{tab:overview} and~\ref{tab:supp_overview}, Fig.~\ref{fig:heldout}).
This specialization reflects a divide in how current approaches handle different task structures: open-set retrieval
versus closed-set ranking, and symmetric matching versus asymmetric reasoning.
Existing UME bi-encoders encode queries and candidates independently, which scales to open-set retrieval over large corpora, yet they remain rigid when a task requires comparing a fixed set of choices.
In contrast, Jev-style decision models~\citep{deusser2026jev,weng2026ownjev,standhartinger2026jevbench} frame diverse tasks as closed-set listwise ranking: they pack the context, question and options into one prompt and output a probability for every option in one forward pass.
This joint encoding assumes that the options are known beforehand, is limited by a finite context window~\citep{deusser2026jev} that long videos or multi-page documents can exceed, and makes predictions sensitive to option order~\citep{song2026jevselection,li2026seeingoptions}.

We introduce \method{}, a general-purpose embedder that retrieves from open corpora as a bi-encoder and, when options are listed in the query, selects among the separately embedded options like a Jev-style model (Fig.~\ref{fig:overview}).
As in \citet{cui2026moemb}, we fine-tune a sparse mixture-of-experts (MoE) MLLM, which offers high capacity at low per-token cost, on 361 training tasks spanning text, images, video, visual documents, GUI and embodied interactions.

Training on such heterogeneous tasks is challenging because they differ in label structure: symmetric or asymmetric matching, closed-set or open-set candidates, and binary or graded relevance.
A standard contrastive loss with one batch-wide softmax ignores these differences and inflates the share of false and easy negatives.
We propose task-dependent contrastive learning (Sec.~\ref{sec:objective}): every batch comes from one task, whose label structure sets the candidates of the softmax, the negatives and whether the loss is symmetric or asymmetric.
To generalize beyond fixed prompt templates~\citep{jiang2025vlm2vec,meng2025vlm2vecv2}, we sample each training query's instruction from pools of 4,086 instructions, and for decision making we train with listwise queries, which list the options in the query (Sec.~\ref{sec:anyprompt}).

\noindent\textbf{Our contributions are threefold.}
\textbf{(1)}~\method{}, one embedder for open-corpus retrieval and Jev-style decision making (Secs.~\ref{sec:method}--\ref{sec:data}).
\textbf{(2)}~Task-dependent contrastive learning with instruction pools and listwise queries (Sec.~\ref{sec:method}).
\textbf{(3)}~State-of-the-art or competitive results (Fig.~\ref{fig:teaser}, Sec.~\ref{sec:experiments}): among compared models of about 2--3B active parameters, \ours leads eight of nine benchmark suites, all seven held-out world-model, VLA and fine-grained visual test sets and most decision benchmarks; under unseen instruction paraphrases, \method{} keeps its mean score, while WeMM-Emb-2B loses 2.73 points (14 tasks) and BToks-2B 4.15 points (12 MMEB tasks).

\section{Related Work}
\label{sec:related}

\textbf{Universal multimodal embedders.}
Since E5-V and VLM2Vec~\citep{jiang2024e5v,jiang2025vlm2vec}, contrastively fine-tuned MLLMs have become the standard approach to universal multimodal embedding, evaluated on M-BEIR, MMEB and MMEB-V2~\citep{wei2024uniir,jiang2025vlm2vec,meng2025vlm2vecv2}.
Subsequent work improves supervision with larger, synthetic or curated training sets~\citep{zhang2025gme,zhou2025megapairs,chen2025mme5,kong2025unite}, hard-negative mining with false-negative filtering~\citep{lin2025mmembed,gu2025unime,gu2025unimev2,thirukovalluru2025b3,jian2025rzenembed}, continual pretraining and alternative output representations~\citep{chen2025moca,song2026uembed}, and multi-stage pipelines with a separately trained reranker~\citep{liu2024lamra} or reranker distillation~\citep{li2025umarvel,cui2026reasontocontrast}.
Other work adds reasoning before embedding~\citep{cui2025ifmtte,lan2025umer1,jiang2026embedrl,cheng2026tteflash,he2026plume,liu2025rge}, omni-modal inputs~\citep{chen2026e5omni,xiao2025lcoemb,xu2025omniembednemotron} or multi-vector matching~\citep{faysse2025colpali,xiao2025metaembed,gunther2025jinav4}.
Recent industrial systems~\citep{li2026qwen3vlembedding,zhou2026wemm,chen2026dme,ovis2026embedding,seedteam2025seedembedding} train on tens to hundreds of millions of pairs in multiple stages, several with distillation from teacher models.
In concurrent work, MetaEncoder~\citep{cheng2026metaencoder} trains a bi-encoder for both closed-set decisions and open-corpus retrieval.
\method{} adapts the candidate set and the loss of one objective to each task's label structure (Sec.~\ref{sec:objective}).

\noindent\textbf{Training recipes for embedding models.}
Many multimodal embedding techniques come from text embedding: often multi-stage contrastive training on BERT-sized and LLM backbones~\citep{wang2022e5,li2023gte,wang2023e5mistral,behnamghader2024llm2vec,muennighoff2024gritlm,nvembed,qwen3embedding,geminiembedding,vera2025embeddinggemma}, single-dataset batches~\citep{li2023gte,geminiembedding,zhou2026wemm,ovis2026embedding} and no in-batch negatives for non-retrieval data~\citep{nvembed}.
False negatives, in-batch or from hard-negative mining~\citep{xiong2020ance}, are reduced by cross-encoder denoising~\citep{qu2020rocketqa}, positive-aware thresholds~\citep{moreira2024nvretriever}, LLM relabeling~\citep{lee2024gecko,thakur2025rlhn} and logit masking~\citep{geminiembedding,qwen3embedding,zhou2026wemm}.
Other work weights negatives by hardness~\citep{robinson2020hardneg,hou2023focalinfonce,lan2025llave,vera2025embeddinggemma} or queries by focal weights~\citep{lin2017focal,ovis2026embedding}, learns global or task- and modality-specific temperatures~\citep{radford2021clip,zhai2023siglip,zhou2026wemm,jian2025rzenembed,chen2026e5omni}, or ends with distillation from rerankers and teacher embedders~\citep{hofstatter2020marginmse,ren2021rocketqav2,zhang2024jasper,li2026qwen3vlembedding,zhou2026wemm,ovis2026embedding}; \citet{li2026whatworks} find that hard-negative mining, false-negative mitigation and hard-batch construction help mainly in combination.
INSTRUCTOR trains with one instruction per dataset and finds multi-task training robust to paraphrases~\citep{su2022instructor}; Promptriever trains with per-query instructions that define relevance~\citep{weller2024promptriever}.
\method{} samples each query's instruction from pools and is tested on unseen paraphrases (Sec.~\ref{sec:anyprompt_eval}).

\section{\method{}}
\label{sec:method}

\suppressfloats[t]
\begin{figure*}[t]
  \centering
  \includegraphics[width=\textwidth]{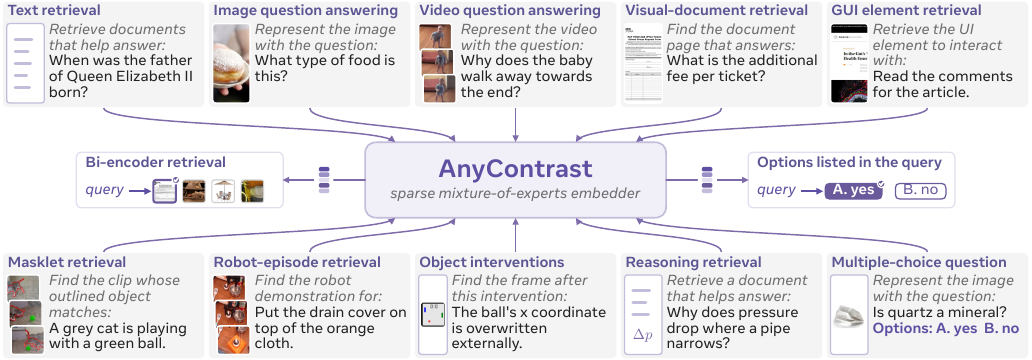}
\vspace{-20pt}
  \caption{\textbf{Overview of \method{}.} One general-purpose sparse MoE embedder serves open-corpus retrieval, closed-set retrieval, and Jev-style decision making across a wide variety of tasks by ranking independently embedded candidates.}\label{fig:overview}
\end{figure*}

\subsection{Unified Formulation}
\label{sec:backbone}

To support both open-corpus retrieval and decisions over listed options with one model, \method{} frames both as ranking independently embedded candidates for a query (Fig.~\ref{fig:overview}).
Formally, a query $q=(\iota,x,\mathcal{A})$ pairs a task instruction $\iota$ with an input $x$ (text, image, video, document page or GUI screenshot) and a possibly empty list of options $\mathcal{A}$.
An encoder $e_\theta$ maps queries and candidates to unit vectors. Given a candidate set $\mathcal{K}(q)$, inference selects
\begin{equation}
c^{\star}=\operatorname*{arg\,max}_{c\in\mathcal{K}(q)}\;e_\theta(q)^{\top}e_\theta(c),\qquad
\mathcal{K}(q)\in\{\mathcal{D},\,\mathcal{Y},\,\mathcal{A}\},
\label{eq:unified}
\end{equation}
where $\mathcal{K}(q)$ is an open corpus $\mathcal{D}$, a label set $\mathcal{Y}$ or the options $\mathcal{A}$ listed in the query.
Retrieval, classification and Jev-style decision making thus differ only in $\mathcal{K}(q)$, while the encoder $e_\theta$ and the inference rule of Eq.~\ref{eq:unified} are shared.

\noindent\textbf{Sparse mixture-of-experts embedder.}
Serving many heterogeneous tasks demands large model capacity, whereas encoding large corpora requires low per-token inference cost.
Following \citet{cui2026moemb}, we parameterize $e_\theta$ using a natively sparse mixture-of-experts (MoE) MLLM, whose feed-forward blocks combine a shared expert $\mathrm{FFN}_{\mathrm{shared}}$ with $E$ routed experts $\mathrm{FFN}_j$. Given a token hidden state $h$, the router $W_r$ selects the $k$ highest-scoring experts, $\mathcal{S}=\operatorname{TopK}(W_r h,\,k)$, and the block computes 
\begin{equation}
\begin{gathered}
\operatorname{MoE}(h)=\gamma\,\mathrm{FFN}_{\mathrm{shared}}(h)+\sum_{j\in\mathcal{S}}\alpha_j\,\mathrm{FFN}_j(h),\\
\alpha_j=\frac{e^{(W_r h)_j}}{\sum_{u\in\mathcal{S}}e^{(W_r h)_u}},\quad \gamma=\operatorname{sigmoid}\big(w_{\mathrm{shared}}^{\top}h\big),
\end{gathered}
\label{eq:moe}
\end{equation}
keeping per-token compute constant regardless of the total expert count $E$, since only $k$ of the $E$ routed experts run on each token.
During fine-tuning, we keep the router frozen and attach a separate low-rank adapter~\citep{hu2021lora} to each routed expert, updating every weight matrix $W$ of $\mathrm{FFN}_j$ to $W+B_jA_j$ so that each expert specializes on the tokens assigned to it, and take the $\ell_2$-normalized final hidden state at an appended \texttt{<emb>} token as the output embedding.

\subsection{Task-Dependent Contrastive Learning}
\label{sec:objective}

\begin{wrapfigure}{r}{0.5\textwidth}
  \centering
  \includegraphics[width=\linewidth]{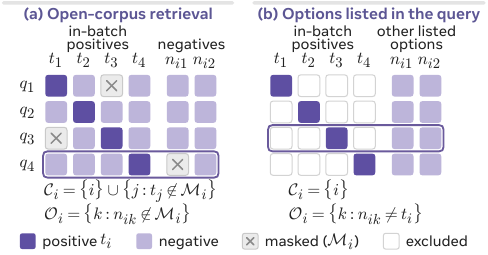}
\caption{\textbf{Task-dependent candidate sets.} Each cell corresponds to one logit of a single-task batch
(Eq.~\ref{eq:retrieval}); the softmax of the framed row runs over its purple cells (Eq.~\ref{eq:candsets}).
(a)~Case $\mathcal{D}$: $q_1$ and $q_3$ are the same query with different positives, so each positive is masked in
the other's row; the mined negative $n_{41}$ scores above $t_4$ by more than $\delta$ and is also masked
(Eq.~\ref{eq:masks}). (b)~Case $\mathcal{A}$: each option is embedded on its own, and the positive option competes only with the other
options listed in its own query.}
\label{fig:taskdep}
\end{wrapfigure}

While a unified inference rule covers all task types, training across them jointly is hindered by their differing label structures.
Applying a standard batch-wide InfoNCE loss treats every task identically, penalizing valid in-batch false negatives and mixing closed-set options with unrelated batch items (Sec.~\ref{sec:ablations}).
To avoid both problems, we introduce \emph{task-dependent contrastive learning}: each global batch $\mathcal{B}$ is drawn from a single task of the training mixture~\citep{li2023gte,geminiembedding,zhou2026wemm}, and the task's label structure determines both which candidates enter the softmax denominator (Eqs.~\ref{eq:retrieval} and~\ref{eq:candsets}, Fig.~\ref{fig:taskdep}) and whether the objective is symmetric or asymmetric (Eq.~\ref{eq:direction}).

Specifically, each sample $i$ has a query $q_i$, a positive $t_i$ and $K_i\ge0$ negatives $n_{ik}$: hard negatives (dataset-provided, mined or built from the task structure) or closed-set negatives (wrong labels, answers, options, UI elements or tools).
Given a learned logit scale $s_g$ shared across tasks in group $g$ (Sec.~\ref{sec:supp_objective}), the query-to-target InfoNCE~\citep{oord2018cpc} term is
\begin{equation}
\ell^{q\to t}_i=-\log\frac{e^{s_g q_i^{\top}t_i}}
  {\sum_{j\in\mathcal{C}_i}e^{s_g q_i^{\top}t_j}+\sum_{k\in\mathcal{O}_i}e^{s_g q_i^{\top}n_{ik}}},
\label{eq:retrieval}
\end{equation}
where $\mathcal{C}_i\subseteq\{1,\dots,N\}$ ($i\in\mathcal{C}_i$) and $\mathcal{O}_i\subseteq\{1,\dots,K_i\}$ index the in-batch positives $t_j$ and the negatives $n_{ik}$ in the denominator.
These index sets instantiate the three inference pools $\mathcal{K}(q)$ of Eq.~\ref{eq:unified} during training:
\begin{equation}
\begin{array}{@{}c@{\quad}l@{\quad}l@{}}
\mathcal{K}(q) & \mathcal{C}_i & \mathcal{O}_i\\\hline
\mathcal{D} & \{i\}\cup\{j: t_j\notin\mathcal{M}_i\} & \{k: n_{ik}\notin\mathcal{M}_i\}\\[1pt]
\mathcal{Y} & \{i\}\cup\{j_y: y\in\mathcal{Y}_{\mathcal{B}}\setminus\{y_i\}\} & \emptyset\\[1pt]
\mathcal{A} & \{i\} & \{k: n_{ik}\neq t_i\}
\end{array}
\label{eq:candsets}
\end{equation}
where $\mathcal{M}_i$ masks likely false negatives (Eq.~\ref{eq:masks}), $y_i$ is the class label of sample $i$, $\mathcal{Y}_{\mathcal{B}}$ denotes the unique labels in $\mathcal{B}$, and $j_y$ indexes the first sample in $\mathcal{B}$ with label $y$, whose positive represents class $y$ in the softmax denominator.


Specifically, Eq.~\ref{eq:candsets} tailors the denominator to each task structure.
For open-corpus retrieval ($\mathcal{K}{=}\mathcal{D}$), unmasked in-batch positives act as corpus distractors alongside explicit negatives (Fig.~\ref{fig:taskdep}a).
For classification without listed labels ($\mathcal{K}{=}\mathcal{Y}$), each query is contrasted against a single representative of every other class in the batch, preventing duplicate class labels from appearing as negatives or inflating the denominator.
When options or labels are supplied in the query ($\mathcal{K}{=}\mathcal{A}$), the query competes strictly against its own distractors (Fig.~\ref{fig:taskdep}b), excluding other batch positives that frequently share the ground-truth label.
Thus, Eq.~\ref{eq:candsets} unifies and extends the restricted negative sets of Qwen3-VL-Emb~\citep{li2026qwen3vlembedding} (for classification) and NV-Embed~\citep{nvembed} (for non-retrieval data) to query-listed options.
Finally, for open-corpus retrieval ($\mathcal{K}{=}\mathcal{D}$), other batch items or mined candidates can also match the query; we remove these likely false negatives from the softmax denominator with the mask set:
\begin{equation}
\begin{aligned}
\mathcal{M}_i={}&\{c:\mathrm{id}(c)=\mathrm{id}(t_i)\}\\
{}\cup{}&\{c:q_i^{\top}c>q_i^{\top}t_i+\delta\}\cup\{t_j:q_j\equiv q_i\}\\
{}\cup{}&\{c:t_i^{\top}c\ge\omega_t\}\cup\{t_j:q_i^{\top}q_j\ge\omega_q\},
\end{aligned}
\label{eq:masks}
\end{equation}
where $\mathrm{id}(\cdot)$ is the item identifier, $c$ ranges over the in-batch positives $t_j$ ($j\neq i$) and the negatives $n_{ik}$, and $\mathcal{M}_i$ collects copies of the positive~\citep{geminiembedding}, candidates that score above the positive by more than a margin $\delta$~\citep{qwen3embedding}, positives of identical queries~\citep{geminiembedding}, and near-duplicates of the positive or of the query, with thresholds $\omega_t,\omega_q$~\citep{zhou2026wemm} (Sec.~\ref{sec:supp_objective}). Masked candidates are excluded from the denominator of Eq.~\ref{eq:retrieval}.

\textbf{Symmetric and asymmetric loss.}
Beyond the candidate set, the label structure also decides whether supervision should be bidirectional.
In symmetric tasks, such as image--caption or paraphrase retrieval, each target corresponds specifically to its query, whereas in asymmetric tasks, a class label, tool, or short answer applies to many queries and cannot uniquely retrieve one.
We include the reverse target-to-query term $\ell^{t\to q}_i$ from CLIP's InfoNCE~\citep{radford2021clip}, which ranks unmasked batch queries for $t_i$ (Sec.~\ref{sec:supp_objective}), on symmetric tasks:
\begin{equation}
\ell_i=\begin{cases}\tfrac12\big(\ell^{q\to t}_i+\ell^{t\to q}_i\big) & \text{symmetric},\\
\ell^{q\to t}_i & \text{asymmetric}.\end{cases}
\label{eq:direction}
\end{equation}
For tasks with graded similarity annotations, binary positive--negative contrasts cannot capture relative ordering; these tasks instead optimize the CoSENT ranking loss~\citep{huang2024cosent} over all batch pairs $(q_a,c_a)$ and $(q_b,c_b)$ with grades $r_a<r_b$ at temperature $\tau_c$:
\begin{equation}
\mathcal{L}_{\mathrm{sts}}=\log\Big(1+\sum_{r_a<r_b}e^{(q_a^{\top}c_a-q_b^{\top}c_b)/\tau_c}\Big).
\label{eq:cosent}
\end{equation}

The loss $\mathcal{L}_{\mathrm{ret}}$ averages $\ell_i$ over the batch for discrete tasks; graded tasks minimize $\mu\mathcal{L}_{\mathrm{sts}}$ with weight $\mu$ (Sec.~\ref{sec:supp_objective}).

\subsection{Varied Instructions and Query Formats}
\label{sec:anyprompt}

\begin{figure*}[t]
  \centering
  \includegraphics[width=3.2in]{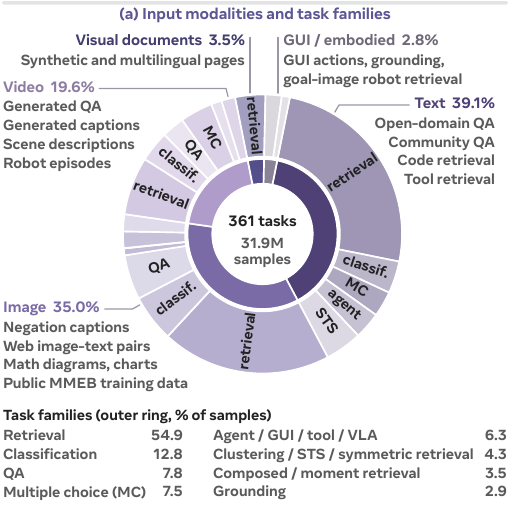}{\phantomsubcaption\label{fig:data_mix}}\hfill
  \includegraphics[width=3.2in]{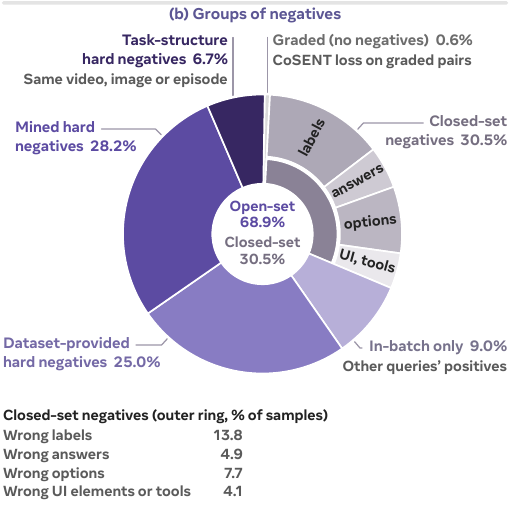}{\phantomsubcaption\label{fig:data_neg}}
  \vspace{-8pt}
  \caption{\textbf{Training data, distribution of the 31.9M training samples.} (a)~Inner ring: input modality; outer
  ring: task families; labels: main data categories per modality. (b)~Inner ring: groups of negatives; outer ring:
  subgroups of the closed-set negatives.}
  \label{fig:data_dist}
\end{figure*}

While task-dependent objectives fit the supervision to each task, a general-purpose embedder must also handle diverse instruction phrasings and switch between open retrieval and option selection at test time.
We address both through randomized instruction pools and through multiple-choice training in two query formats.

\noindent\textbf{Instruction pools.}
Training each task with a single fixed prompt~\citep{jiang2025vlm2vec,meng2025vlm2vecv2} exposes the model to only one phrasing per task and leaves it brittle to wording variations.
Instead, for a training query from task $\sigma$, we sample its instruction from a mixture of five pools, $\iota\sim\sum_{m}\alpha_{\sigma,m}\,\mathrm{Unif}(P_{\sigma,m})$, weighted by $\alpha_{\sigma,m}$.
These pools comprise (1) the canonical instruction of $\sigma$, (2) paraphrases of it, (3) canonical instructions from related tasks of the same type, (4) shared task-type templates, and (5) generic prompts such as ``Represent the given content for retrieval.''

\noindent\textbf{Listwise queries.}
To extend a bi-encoder to Jev-style decision-making over prompt-listed candidates, we format closed-set decision tasks and a subset of our multiple-choice data as listwise queries ($\mathcal{K}{=}\mathcal{A}$), embedding the candidate list $\mathcal{A}$ directly in the query while scoring each option independently.
The remaining multiple-choice examples retain the open answer-retrieval format ($\mathcal{K}{=}\mathcal{D}$), omitting options from the query so the model must retrieve the answer without candidate hints.
Formally, given an input $x$, option set $\mathcal{A}$, and ground-truth answer $o^{+}\in\mathcal{A}$, each item defines $t_i=o^{+}$ and distractors $\{n_{ik}\}=\mathcal{A}\setminus\{o^{+}\}$, paired with $q_i=(\iota,x,\mathcal{A})$ under $\mathcal{K}{=}\mathcal{A}$ or $q_i=(\iota,x,\emptyset)$ under $\mathcal{K}{=}\mathcal{D}$.


\section{Training Data}
\label{sec:data}

\subsection{Task Mixture}
\label{sec:data_mix}
Our training mixture spans 361 tasks and 31.9M samples across text, images, videos, visual documents, and GUI or robot-camera frames (Fig.~\ref{fig:data_mix}; data categories in Fig.~\ref{fig:data_sources}).
We organize these tasks into eight families: retrieval (54.9\% of the samples); classification (12.8\%); question answering (7.8\%); multiple choice (7.5\%), including decision tasks such as entailment or clip order; agent, GUI, tool, and VLA tasks (6.3\%); clustering, semantic textual similarity, and symmetric text retrieval (4.3\%); composed and moment retrieval (3.5\%); and grounding (2.9\%).

\subsection{Negative Construction}
\label{sec:negatives}
Beyond the in-batch negatives used for retrieval (Sec.~\ref{sec:objective}), we assign each task to one of six negative-construction groups (Fig.~\ref{fig:data_neg}; Sec.~\ref{sec:supp_data}).
Two groups rely solely on batch-level supervision, \emph{in-batch only} (61 tasks, 9.0\% of the samples) and \emph{graded} (0.6\%; CoSENT, Eq.~\ref{eq:cosent}), while the remaining four supply explicit per-sample negatives:

\noindent\textbf{Negatives provided by the dataset.}
Across 79 tasks (25.0\%), we retain the hard negatives released with the text and image retrieval datasets, \eg, passages, passages that violate the query's instruction, or negated captions.

\noindent\textbf{Negatives formed by task structure.}
For 23 tasks (6.7\%), we build negatives from other parts of the query's own video, image, or episode, \eg, distinct moments, masklets, or tracks within the same video, other regions of the same image, or alternative screens from the same GUI episode (Sec.~\ref{sec:supp_data} details the robot goal-image case).

\noindent\textbf{Mined by embeddings.}
For the 52 largest tasks lacking per-sample negatives, we use an earlier checkpoint of our model to retrieve candidate negatives within the same task.
Following NV-Retriever~\citep{moreira2024nvretriever}, we keep a few candidates per sample that score below the positive by both a relative and an absolute margin; for image--caption, composed-image, and selected text retrieval tasks, we also use two LLM judges to filter false negatives.
We use mined negatives only from task groups whose measured false-negative rate has a Wilson upper bound of at most 15\% (Tab.~\ref{tab:mining}), so 45 of the 52 tasks use their mined negatives and seven use in-batch negatives only.

\noindent\textbf{Closed set.}
Across 148 tasks (30.5\%), negatives are incorrect candidates from a fixed set: wrong class labels (13.8\%, drawn from other labels in the batch under $\mathcal{K}{=}\mathcal{Y}$ or from stored distractors); incorrect answers (4.9\%, \eg, answers to other questions about the same image or video); distractor options in multiple-choice questions (7.7\%, listed in the query under $\mathcal{K}{=}\mathcal{A}$ or withheld); and other UI elements from the same screenshot or candidate tools (4.1\%).


\section{Experiments}
\label{sec:experiments}
\suppressfloats[t]

\subsection{Setup}
\label{sec:setup}

\textbf{Implementation details.}
\method{} is initialized from Qwen3.5-35B-A3B~\citep{qwenteam2026qwen35} (3.1B of 35B parameters active); each routed
expert gets a LoRA adapter of rank 64 and scale 128, and the router stays frozen.
We train with AdamW, a peak learning rate of $5{\times}10^{-5}$ with 100 warmup steps and cosine
decay, and a global batch of 512 for 62.2k iterations in bf16 on 64 H200 GPUs; inputs have at most 2,048 tokens, images
128--768 visual tokens and videos 8 frames.
We then continue training on a replay of the mixture plus additional data at a peak learning rate of $5{\times}10^{-6}$,
for 38.2M training samples in total (Sec.~\ref{sec:supp_impl}).
We list the full training configuration in Tab.~\ref{tab:supp_hparams}.

\begin{table*}[!h]
\renewcommand{\arraystretch}{1.3}
\scriptsize
\centering
\caption{\textbf{MMEB-V2 by leaderboard category for models with about 2--3B active parameters} (all sizes: \cref{tab:supp_mmeb_v2}). Ov: modality mean; All: 78-task mean. Marks as in \cref{tab:overview}. Bold: best; underline: second best, within each group.}
\vspace{-8pt}
\label{tab:mmeb_v2}
\setlength{\tabcolsep}{2.4pt}
\resizebox{\textwidth}{!}{%
\begin{tabular}{lccccccccccccccccc}
\toprule
\multirow{2}{*}{\textbf{Model}} & \textbf{Act.} & \multicolumn{5}{c}{\textbf{Image}} & \multicolumn{5}{c}{\textbf{Video}} & \multicolumn{5}{c}{\textbf{Visual Document}} & \multirow{2}{*}{\textbf{All}} \\
\cmidrule(lr){3-7}\cmidrule(lr){8-12}\cmidrule(lr){13-17}
 & \textbf{(B)} & CLS & QA & RET & GD & \textbf{Ov} & CLS & QA & RET & MRT & \textbf{Ov} & V1 & V2 & VR & OOD & \textbf{Ov} & \\
\midrule
\textbf{\# Datasets}$\rightarrow$ & & 10 & 10 & 12 & 4 & 36 & 5 & 5 & 5 & 3 & 18 & 10 & 4 & 6 & 4 & 24 & 78 \\
\midrule
\rowcolor{plmgray}\multicolumn{18}{l}{\textbf{\textit{Trained only on public MMEB training data}}} \\
\hspace{1em}MMEmb-R1-2B\textsuperscript{P} & 2.1 & 63.5 & \underline{73.7} & \underline{70.2} & \underline{89.8} & \underline{71.5} & \textbf{59.8} & \underline{60.3} & \textbf{50.6} & \textbf{49.2} & \textbf{55.6} & \underline{82.0} & \underline{55.7} & 80.7 & 56.7 & \underline{73.2} & \underline{68.3} \\
\hspace{1em}RIME-2B\textsuperscript{S} & 2.2 & \textbf{68.06} & 64.35 & 69.84 & 82.12 & 69.19 & 48.16 & 52.10 & 33.64 & 39.25 & 43.73 & 76.37 & 51.35 & 81.68 & 63.90 & 71.45 & 64.01 \\
\hspace{1em}UMER-E-2B\textsuperscript{P} & 2.2 & 64.4 & 64.9 & \underline{70.2} & 78.4 & 68.0 & 43.0 & 50.6 & 34.7 & 32.8 & 41.1 & 76.1 & 50.1 & 82.8 & \underline{68.3} & 72.2 & 63.1 \\
\hspace{1em}UME-R1-2B\textsuperscript{S} & 2.2 & 64.81 & 62.78 & 67.62 & 77.17 & 66.56 & 44.32 & 50.95 & 32.93 & 39.70 & 42.23 & 72.40 & 46.16 & 79.22 & -- & -- & 61.26\textsuperscript{$\ast$} \\
\hspace{1em}VLM2Vec-V2-2B\textsuperscript{O} & 2.2 & 62.93 & 56.42 & 69.60 & 77.12 & 64.92 & 39.24 & 34.66 & 28.38 & 37.55 & 34.67 & 74.39 & 44.61 & 79.33 & -- & -- & 59.01\textsuperscript{$\ast$} \\
\hspace{1em}BToks-2B (paper)\textsuperscript{P\,$\circ$} & 2.2 & 64.3 & 59.8 & 68.8 & 77.4 & 66.0 & 43.7 & 47.0 & 33.0 & 33.6 & 39.9 & 71.1 & 38.6 & 81.3 & 38.1\textsuperscript{$\circ$} & 62.7\textsuperscript{$\circ$} & 59.0\textsuperscript{$\circ$} \\
\hspace{1em}MoEMB-A3B\textsuperscript{H\,$\dagger$} & 3.1 & 62.62 & \textbf{74.67} & \textbf{72.31} & \textbf{91.42} & \textbf{72.40} & \underline{58.20} & \textbf{66.91} & \underline{47.09} & 45.32 & \underline{55.39} & \textbf{85.19} & \textbf{62.16} & \textbf{88.30} & \textbf{70.51} & \textbf{79.68} & \textbf{70.71} \\
\rowcolor{plmgray}\multicolumn{18}{l}{\textbf{\textit{Trained with external data}}} \\
\hspace{1em}Wianmu-3B\textsuperscript{S} & 2.9 & \underline{74.71} & 79.31 & \underline{79.30} & 94.12 & 79.68 & 84.81 & 71.69 & \underline{63.35} & \underline{58.34} & \underline{70.79} & 88.76 & \underline{61.04} & 88.42 & 69.20 & \textbf{80.80} & \underline{77.97} \\
\hspace{1em}WeMM-Emb-2B\textsuperscript{S} & 2.2 & 74.70 & 79.23 & 79.28 & 94.03 & 79.63 & 84.85 & \underline{71.70} & \textbf{63.41} & \textbf{58.35} & \textbf{70.82} & \underline{88.79} & 60.74 & 88.45 & 69.11 & 80.75 & 77.94 \\
\hspace{1em}Ovis-VL-Emb-2B\textsuperscript{S} & 2.0 & \textbf{76.87} & \textbf{82.05} & 77.69 & \underline{95.17} & \textbf{80.62} & \underline{85.32} & 64.86 & 56.87 & 57.63 & 67.12 & \textbf{88.87} & 57.08 & 89.04 & \textbf{70.02} & 80.47 & 77.46 \\
\hspace{1em}DME-Small\textsuperscript{S} & 2.2 & 68.63 & 76.21 & 75.59 & 94.30 & 75.91 & 84.46 & 61.90 & 55.48 & 57.39 & 65.63 & 86.99 & 56.24 & \textbf{90.32} & \underline{69.98} & 79.86 & 74.75 \\
\hspace{1em}Eddy-VL-Emb-v2\textsuperscript{S} & 2.0 & 72.45 & 74.16 & 77.70 & 93.33 & 76.99 & 80.13 & 60.40 & 53.83 & 49.78 & 62.28 & 86.97 & 59.53 & 87.99 & 68.10 & 79.51 & 74.37 \\
\hspace{1em}Qwen3-VL-Emb-2B\textsuperscript{S} & 2.1 & 70.34 & 74.27 & 74.85 & 88.55 & 74.96 & 71.94 & 64.94 & 53.88 & 53.26 & 61.87 & 84.36 & \textbf{65.34} & 86.43 & 69.41 & 79.22 & 73.25 \\
\hspace{1em}BToks-2B\textsuperscript{S\,$\ddagger$} & 2.1 & 66.33 & 68.39 & 72.60 & 89.38 & 71.55 & 69.11 & 42.32 & 40.93 & 40.80 & 49.12 & 86.39 & 53.95 & 86.51 & 66.93 & 77.77 & 68.29 \\
\hspace{1em}UEmbed-2B (dense)\textsuperscript{S} & 2.2 & 59.21 & 67.91 & 68.81 & 85.58 & 67.76 & 56.26 & 52.76 & 45.75 & 41.78 & 49.96 & 82.31 & 59.89 & 85.60 & 67.90 & 76.99 & 66.49 \\
\rowcolor{plmteal}\hspace{1em}\textbf{\ours} & 3.1 & 73.07 & \underline{80.86} & \textbf{79.93} & \textbf{97.10} & \underline{80.19} & \textbf{87.10} & \textbf{74.15} & 60.29 & 54.73 & 70.66 & 88.50 & 58.96 & \underline{89.70} & 69.84 & \underline{80.77} & \textbf{78.17} \\
\bottomrule
\end{tabular}}
\end{table*}

\begin{figure*}[t]
  \centering
  \includegraphics[width=\textwidth]{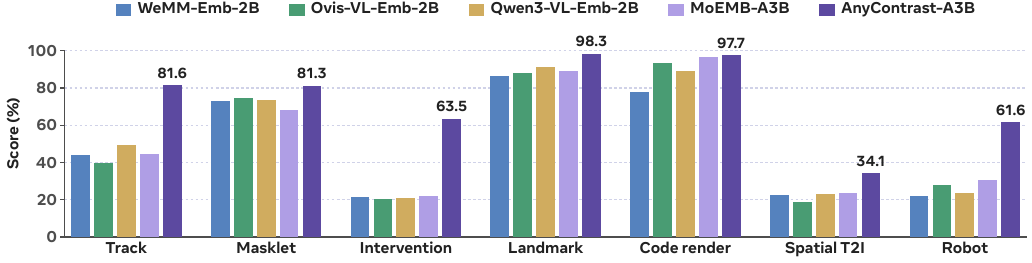}
  \vspace{-20pt}
  
  \caption{Results on world-model, VLA and fine-grained visual test sets (all sizes: Tab.~\ref{tab:supp_heldout}).}
  \label{fig:heldout}
\end{figure*}

\begin{table*}[t]
\renewcommand{\arraystretch}{1.3}
\centering
\caption{\textbf{MMEB-V3 text and agent subsets for models with about 2--3B active parameters} (all sizes: \cref{tab:supp_mmeb_v3}). \textsuperscript{S}:~self-reported; other cells: evaluated with our code. (n): number of tasks. Bold: best; underline: second best.}
\vspace{-8pt}
\label{tab:mmeb_v3}
\setlength{\tabcolsep}{3pt}
\resizebox{\ifdim\width>\textwidth\textwidth\else\width\fi}{!}{%
\begin{tabular}{lcccccccccccc}
\toprule
\multirow{2}{*}{\textbf{Model}} & \multicolumn{8}{c}{\textbf{Text (nDCG@5)}} & \multicolumn{4}{c}{\textbf{Agent (hit@1)}} \\
\cmidrule(lr){2-9}\cmidrule(lr){10-13}
 & \shortstack{NanoBEIR\strut\\(13)\strut} & \shortstack{BRIGHT\strut\\(12)\strut} & \shortstack{R2MED\strut\\(8)\strut} & \shortstack{FollowIR\strut\\(3)\strut} & \shortstack{InfoSearch\strut\\(6)\strut} & \shortstack{LongEmbed\strut\\(6)\strut} & \shortstack{MultiConIR\strut\\(5)\strut} & \shortstack{\textbf{Avg}\strut\\(53)\strut} & \shortstack{Tool\strut\\(35)\strut} & \shortstack{GUI\strut\\(8)\strut} & \shortstack{Memory\strut\\(4)\strut} & \shortstack{\textbf{Avg}\strut\\(47)\strut} \\
\midrule
\rowcolor{plmgray}\multicolumn{13}{l}{\textbf{\textit{Trained only on public MMEB training data}}} \\
\hspace{1em}VLM2Vec-V2-2B & 41.24 & 5.64 & 14.52 & 28.24 & 35.41 & 16.29 & 49.96 & 25.75 & 27.74 & 30.54\textsuperscript{$\ast$} & 23.17 & -- \\
\hspace{1em}MoEMB-A3B\textsuperscript{$\dagger$} & 57.54 & 12.16 & \underline{32.24} & 47.74 & 46.56 & 61.23 & 62.04 & 42.49 & 36.75 & \underline{41.62} & 28.21 & 36.85 \\
\rowcolor{plmgray}\multicolumn{13}{l}{\textbf{\textit{Trained with external data}}} \\
\hspace{1em}WeMM-Emb-2B & 58.76 & \textbf{21.39} & 26.54 & 50.93 & \underline{70.71} & \underline{61.80} & 59.71 & \underline{46.78} & \underline{48.49} & 37.37 & \textbf{34.98} & \underline{45.45} \\
\hspace{1em}Ovis-VL-Emb-2B & 58.63 & 12.79 & 24.76 & 47.19 & 55.69 & 56.41 & \textbf{65.83} & 42.59 & 43.80 & 38.18 & \underline{31.14} & 41.77 \\
\hspace{1em}Qwen3-VL-Emb-2B & 58.56 & 10.33 & 23.04 & 47.81 & 47.77 & 54.47 & 62.13 & 40.32 & 43.03 & 33.05 & 28.54 & 40.10 \\
\hspace{1em}BToks-2B\textsuperscript{$\ddagger$} & 51.00 & 10.06 & 18.12 & 40.78 & 46.63 & 42.56 & 53.58 & 34.98 & 36.99 & 32.63\textsuperscript{$\ast$} & 24.57 & -- \\
\hspace{1em}UEmbed-2B (dense) & \underline{62.37}\textsuperscript{S} & 14.94\textsuperscript{S} & 25.15\textsuperscript{S} & \textbf{57.66}\textsuperscript{S} & 47.31\textsuperscript{S} & 61.10\textsuperscript{S} & \underline{65.50}\textsuperscript{S} & 44.19\textsuperscript{S} & 36.40\textsuperscript{S} & 39.09\textsuperscript{S} & 30.35\textsuperscript{S} & 36.34\textsuperscript{S} \\
\rowcolor{plmteal}\hspace{1em}\textbf{\ours} & \textbf{67.47} & \underline{19.33} & \textbf{38.67} & \underline{56.16} & \textbf{80.09} & \textbf{65.79} & 61.18 & \textbf{52.23} & \textbf{51.73} & \textbf{45.22} & 30.52 & \textbf{48.82} \\
\bottomrule
\end{tabular}}
\end{table*}

\begin{table*}[t]
\renewcommand{\arraystretch}{1.3}
\scriptsize
\centering
\caption{\textbf{MRMR subtasks for models with about 2--3B active parameters} (all sizes: \cref{tab:supp_mrmr}). Metric: nDCG@10 (Negation: 4-way hit@1); all models are evaluated with our code. Bold: best; underline: second best.}
\vspace{-8pt}
\label{tab:mrmr}
\setlength{\tabcolsep}{4pt}
\resizebox{\textwidth}{!}{%
\begin{tabular}{lcccccccccccc}
\toprule
\multirow{2}{*}{\textbf{Model}} & \multicolumn{4}{c}{\textbf{Knowledge}} & \multicolumn{4}{c}{\textbf{Theorem}} & \multicolumn{3}{c}{\textbf{Contradiction}} & \multirow{2}{*}{\textbf{Avg}} \\
\cmidrule(lr){2-5}\cmidrule(lr){6-9}\cmidrule(lr){10-12}
 & Art & Med. & Sci. & Hum. & Math & Phys. & Eng. & Bus. & Neg. & Design & Traffic & \\
\midrule
\rowcolor{plmgray}\multicolumn{13}{l}{\textbf{\textit{Trained only on public MMEB training data}}} \\
\hspace{1em}RIME-2B & 63.51 & 49.68 & 62.95 & 55.05 & 23.52 & 31.97 & 28.42 & 43.71 & 10.50 & 50.47 & 36.20 & 41.45 \\
\hspace{1em}UME-R1-2B & 70.85 & 48.88 & 60.60 & 57.82 & 21.34 & 31.45 & 27.19 & 47.01 & \underline{11.50} & 33.67 & 30.06 & 40.03 \\
\hspace{1em}VLM2Vec-V2-2B & 53.10 & 28.88 & 43.37 & 39.87 & 11.71 & 22.31 & 22.48 & 43.04 & 11.00 & 8.30 & 24.97 & 28.09 \\
\hspace{1em}MoEMB-A3B\textsuperscript{$\dagger$} & 74.51 & 46.46 & 57.63 & 53.70 & 28.49 & 30.78 & 29.25 & 50.12 & 4.50 & 27.25 & 45.50 & 40.74 \\
\rowcolor{plmgray}\multicolumn{13}{l}{\textbf{\textit{Trained with external data}}} \\
\hspace{1em}WeMM-Emb-2B & 76.61 & \underline{63.42} & 76.41 & 73.57 & 32.73 & \underline{49.72} & \underline{37.87} & \underline{56.53} & 10.50 & 50.56 & 42.55 & \underline{51.86} \\
\hspace{1em}Ovis-VL-Emb-2B & \underline{77.98} & 62.51 & \underline{78.51} & \underline{78.91} & \underline{32.77} & 46.98 & 35.49 & 55.62 & 6.00 & 39.69 & \underline{45.52} & 50.91 \\
\hspace{1em}Qwen3-VL-Emb-2B & 75.23 & 59.84 & 74.51 & 77.73 & 30.14 & 42.61 & 34.55 & 51.86 & 7.00 & 58.23 & 44.23 & 50.54 \\
\hspace{1em}BToks-2B\textsuperscript{$\ddagger$} & 72.03 & 48.21 & 62.22 & 62.30 & 22.54 & 36.06 & 29.12 & 49.01 & \textbf{14.50} & 46.42 & 35.97 & 43.49 \\
\hspace{1em}UEmbed-2B (dense) & 61.72 & 55.93 & 68.85 & 72.20 & 26.57 & 33.36 & 31.85 & 50.79 & 6.50 & \underline{65.89} & 44.19 & 47.08 \\
\rowcolor{plmteal}\hspace{1em}\textbf{\ours} & \textbf{84.79} & \textbf{70.85} & \textbf{80.35} & \textbf{82.80} & \textbf{56.55} & \textbf{55.80} & \textbf{48.67} & \textbf{61.38} & 2.00 & \textbf{80.08} & \textbf{66.00} & \textbf{62.66} \\
\bottomrule
\end{tabular}}
\end{table*}
\vspace{-7pt}

\begin{table*}[t]
\renewcommand{\arraystretch}{1.3}
\scriptsize
\centering
\caption{\textbf{Decision benchmarks for models with about 2--3B active parameters.} Accuracy (\%) over the options listed in the query; all models are evaluated with our code. Protocol: Sec.~\ref{sec:supp_protocol}. Bold: best; underline: second best.}
\vspace{-8pt}
\label{tab:mcq}
\setlength{\tabcolsep}{4pt}
\resizebox{\textwidth}{!}{%
\begin{tabular}{lcccccccccc}
\toprule
\textbf{Model} & \shortstack{JEVBench\strut\\(orig.)\strut} & \shortstack{JEVBench\strut\\(hard)\strut} & ImaJEV & MMLU & MMMU & \shortstack{Video-\strut\\MMMU\strut} & \shortstack{Natural-\strut\\Bench\strut} & \shortstack{Temp-\strut\\Compass\strut} & \shortstack{MMLU-\strut\\Pro\strut} & \shortstack{MMMU-\strut\\Pro\strut} \\
\midrule
\rowcolor{plmgray}\multicolumn{11}{l}{\textbf{\textit{Trained only on public MMEB training data}}} \\
\hspace{1em}VLM2Vec-V2-2B & 31.94 & 38.74 & 33.53 & 28.53 & n/a & n/a & 50.41 & 33.04 & 12.57 & n/a \\
\hspace{1em}MoEMB-A3B\textsuperscript{$\dagger$} & \underline{79.17} & \underline{58.56} & \textbf{77.46} & \underline{77.14} & \underline{61.60} & \textbf{55.11} & \textbf{81.71} & \underline{67.85} & \underline{52.73} & \underline{39.72} \\
\rowcolor{plmgray}\multicolumn{11}{l}{\textbf{\textit{Trained with external data}}} \\
\hspace{1em}WeMM-Emb-2B & 44.44 & 35.14 & \underline{67.05} & 45.82 & 46.25 & 39.56 & 73.19 & 62.59 & 23.92 & 25.27 \\
\hspace{1em}Ovis-VL-Emb-2B & 48.61 & 33.33 & 61.27 & 44.03 & 42.27 & 30.89 & 74.91 & 59.87 & 22.35 & 23.47 \\
\hspace{1em}Qwen3-VL-Emb-2B & 45.83 & 30.63 & 60.12 & 41.79 & 43.06 & 32.44 & 73.55 & 60.51 & 18.52 & 23.08 \\
\hspace{1em}BToks-2B\textsuperscript{$\ddagger$} & 47.22 & 36.04 & 58.38 & 43.23 & n/a & n/a & 73.55 & 53.35 & 20.27 & n/a \\
\hspace{1em}UEmbed-2B (dense) & 37.50 & 37.84 & 60.69 & 37.41 & 40.23 & 32.11 & 76.34 & 58.80 & 18.17 & 20.76 \\
\rowcolor{plmteal}\hspace{1em}\textbf{\ours} & \textbf{98.61} & \textbf{65.77} & \textbf{77.46} & \textbf{77.54} & \textbf{62.24} & \underline{53.22} & \underline{77.91} & \textbf{72.41} & \textbf{54.04} & \textbf{41.83} \\
\bottomrule
\end{tabular}}
\end{table*}

\begin{table*}[t]
\renewcommand{\arraystretch}{1.3}
\centering
\scriptsize
\caption{\textbf{MTEB(eng,~v2) by task type for models with about 2--3B active parameters} (all sizes: \cref{tab:supp_mteb}). All models are evaluated with our code. Cls: classification, Clust: clustering, PairCls: pair classification, Rerank: reranking, Retr: retrieval, STS: semantic textual similarity, Summ: summarization. (n): number of tasks. Bold: best; underline: second best.}
\vspace{-8pt}
\label{tab:mteb}
\setlength{\tabcolsep}{4pt}
\resizebox{\textwidth}{!}{%
\begin{tabular}{lccccccccc}
\toprule
\textbf{Model} & Cls (8) & Clust (8) & PairCls (3) & Rerank (2) & Retr (10) & STS (9) & Summ (1) & Mean (Task) & Mean (Type) \\
\midrule
\rowcolor{plmgray}\multicolumn{10}{l}{\textbf{\textit{Trained only on public MMEB training data}}} \\
\hspace{1em}VLM2Vec-V2-2B & 67.51 & 43.53 & 59.09 & 40.70 & 33.34 & 66.58 & 24.90 & 51.33 & 47.95 \\
\hspace{1em}MoEMB-A3B\textsuperscript{$\dagger$} & 82.41 & 49.22 & \textbf{84.99} & 47.72 & 47.62 & 81.27 & \textbf{40.12} & 64.66 & 61.91 \\
\rowcolor{plmgray}\multicolumn{10}{l}{\textbf{\textit{Trained with external data}}} \\
\hspace{1em}WeMM-Emb-2B & \underline{85.36} & 52.36 & 83.05 & 45.62 & 51.95 & 82.00 & \underline{36.04} & 66.73 & 62.34 \\
\hspace{1em}Ovis-VL-Emb-2B & 79.03 & 48.60 & 82.43 & 46.40 & 51.38 & 81.02 & 34.57 & 64.36 & 60.49 \\
\hspace{1em}Qwen3-VL-Emb-2B & 83.80 & \underline{54.61} & 82.45 & \underline{47.74} & \underline{53.78} & \textbf{83.50} & 31.88 & \underline{67.59} & \underline{62.54} \\
\hspace{1em}BToks-2B\textsuperscript{$\ddagger$} & 73.74 & 48.07 & 76.67 & 44.48 & 42.99 & 77.05 & 28.98 & 59.65 & 56.00 \\
\hspace{1em}UEmbed-2B (dense) & 76.83 & 47.00 & \underline{84.81} & 46.94 & 52.83 & \underline{82.74} & 33.12 & 64.51 & 60.61 \\
\rowcolor{plmteal}\hspace{1em}\textbf{\ours} & \textbf{90.85} & \textbf{58.21} & 82.47 & \textbf{50.08} & \textbf{59.45} & 81.59 & 33.91 & \textbf{70.80} & \textbf{65.22} \\
\bottomrule
\end{tabular}}
\vspace{-8pt}
\end{table*}

\noindent\textbf{Benchmarks.}
We evaluate on the nine suites of Tab.~\ref{tab:overview}: MMEB-V2~\citep{meng2025vlm2vecv2} (leaderboard
protocol~\citep{tigerlab2026mmebleaderboard}), the text and agent (tool, GUI and memory) subsets of
MMEB-V3~\citep{mmebv3}, MTEB(eng,~v2)~\citep{enevoldsen2025mmteb,mteb}, the public tasks of RTEB~\citep{liu2025rteb},
text+video MVEB~\citep{elassadi2026mveb}, MRMR~\citep{zhang2025mrmr}, and MMLU-Pro~\citep{wang2024mmlupro} and
MMMU-Pro~\citep{yue2024mmmupro}, which, like eight further decision benchmarks (Tab.~\ref{tab:mcq}), are scored as
retrieval of the correct option among the listed options.
Seven world-model, VLA and fine-grained visual test sets are held-out splits of task types in our training
mixture, and we evaluate every model with our code (Fig.~\ref{fig:heldout}; protocols:
Sec.~\ref{sec:supp_protocol}).

\noindent\textbf{Baselines.}
We compare with models of about 2--3B active parameters trained only on public MMEB training data
(MMEmb-R1~\citep{wang2026mmembr1}, RIME~\citep{wu2026rime}, ReLoop-UME~\citep{wang2026reloopume},
UMER~\citep{chen2026umer}, PLUME~\citep{he2026plume}, UME-R1~\citep{lan2025umer1}, VLM2Vec-V2~\citep{meng2025vlm2vecv2},
BToks-2B (paper)~\citep{sun2026btoks}, MoEMB-A3B~\citep{cui2026moemb}) or with external data
(WeMM-Emb~\citep{zhou2026wemm}, Ovis-VL-Emb~\citep{ovis2026embedding}, Qwen3-VL-Emb~\citep{li2026qwen3vlembedding},
the released BToks-2B checkpoint, DME~\citep{chen2026dme}, UEmbed~\citep{song2026uembed} and the MMEB-V2 leaderboard
entries Wianmu-3B and Eddy-VL-Emb-v2~\citep{tigerlab2026mmebleaderboard}).
Sec.~\ref{sec:supp_protocol} gives the inclusion rule and the inputs of all models.

\subsection{Main Results}
\label{sec:main_results}

Among compared models with 2--3B active parameters, \ours leads on eight of the nine evaluation suites and achieves the highest seven-suite average (63.90 \vs 59.06 for WeMM-Emb-2B; Tabs.~\ref{tab:overview} and~\ref{tab:mmeb_v2}). On MMEB-V2, it has the best 78-task mean (78.17) and is within 0.5 points of the best model on each modality mean (image 80.19 \vs 80.62, video 70.66 \vs 70.82, visual documents 80.77 \vs 80.80; Tab.~\ref{tab:mmeb_v2}). Its largest gains are on reasoning-intensive retrieval—leading 10 of 11 MRMR subtasks, all but Negation (62.66 \vs 51.86; Tab.~\ref{tab:mrmr})—as well as MMEB-V3 text (52.23 \vs 46.78; Tab.~\ref{tab:mmeb_v3}) and MTEB(eng,~v2) classification and retrieval (90.85 and 59.45 \vs 85.36 and 53.78; Tab.~\ref{tab:mteb}). It also leads RTEB (70.81 \vs 67.05 for Ovis-VL-Emb-2B), MMLU-Pro and MMMU-Pro (54.04 and 41.83 \vs 52.73 and 39.72 for MoEMB-A3B); only on MVEB is WeMM-Emb-2B ahead (64.71 \vs 63.79; Tab.~\ref{tab:overview}). On decision benchmarks, \ours ranks first on eight of ten tasks, including both JEVBench sets (98.61 and 65.77 \vs 79.17 and 58.56 for MoEMB-A3B), and ties with MoEMB-A3B on ImaJEV (Tab.~\ref{tab:mcq}); MoEMB-A3B is ahead on Video-MMMU and NaturalBench (55.11 and 81.71 \vs 53.22 and 77.91). On the MMEB-V3 agent subsets, \ours leads tool and GUI retrieval (51.73 and 45.22), while WeMM-Emb-2B is ahead on memory retrieval (34.98 \vs 30.52; Tab.~\ref{tab:mmeb_v3}).

Beyond standard suites, \ours ranks first across all seven world-model, VLA, and fine-grained visual test sets, posting its widest margins on object interventions (63.46 \vs 22.04), track retrieval (81.57 \vs 49.18), and robot-episode retrieval (61.59 \vs 30.62; Fig.~\ref{fig:heldout}). Even against larger 8--9B embedders (WeMM-Emb-9B, Ovis-VL-Emb-9B and Qwen3-VL-Emb-8B), \ours achieves the highest seven-suite average over the subset of tasks each baseline covers (63.99 \vs 62.96 for WeMM-Emb-9B, 63.93 \vs 62.47 for Ovis-VL-Emb-9B and 63.90 \vs 58.73 for Qwen3-VL-Emb-8B; Tab.~\ref{tab:supp_overview}; Sec.~\ref{sec:supp_results}). Across model sizes, \ours also has the best MMEB-V3 text average, leading four of the seven text categories (Tab.~\ref{tab:supp_mmeb_v3}), and the best MRMR average, leading all four Theorem subtasks (Tab.~\ref{tab:supp_mrmr}). Among the models we evaluate, it leads both MTEB(eng,~v2) means (Tab.~\ref{tab:supp_mteb}), and the three larger embedders stay below it on all seven held-out test sets, most on object interventions (Tab.~\ref{tab:supp_heldout}).

\subsection{Ablations}
\label{sec:ablations}
\begin{figure*}[t]
  \centering
  \begin{minipage}[t]{0.485\textwidth}
  \centering
  \includegraphics[width=\linewidth]{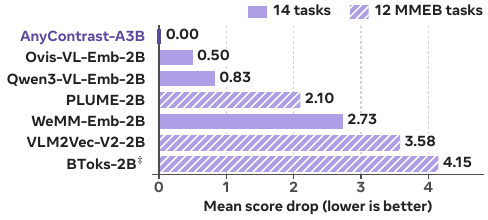}
  \caption{\textbf{Robustness to unseen paraphrases.} Mean drop from the default instruction to four paraphrases
  on 14 tasks.}
  \label{fig:anyprompt}
  \end{minipage}\hfill
  \begin{minipage}[t]{0.485\textwidth}
  \centering
  \includegraphics[width=\linewidth]{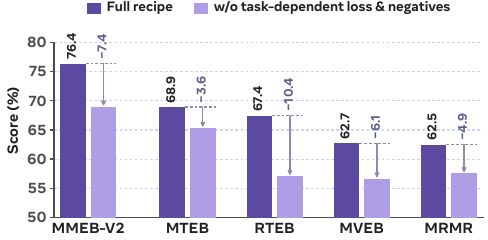}
  \caption{Effect of the task-dependent loss and negatives.}
  \label{fig:ablation}
  \end{minipage}
\end{figure*}

\label{sec:anyprompt_eval}
\textbf{Robustness to instruction paraphrases.} To test sensitivity to wording, we replace each task's default instruction with four unseen, LLM-generated paraphrases excluded from all instruction pools. We test 14 tasks spanning image, video, visual-document, GUI, tool and text domains, as well as the 12-task MMEB subset for three MMEB-only baselines (Sec.~\ref{sec:supp_anyprompt_test}). Our model scores 72.20 with default instructions and 72.21 with paraphrases on the 14-task benchmark (70.82 and 70.84 on the 12 MMEB tasks), whereas 2B baselines in Fig.~\ref{fig:anyprompt} drop by 0.50 to 4.15 points on average. Under the worst paraphrase, \ours degrades by only 0.13 points on the 14 tasks, \vs 1.06 points for our 298-task model trained with fixed instructions and 1.91 to 4.51 points for the 2B baselines (Tab.~\ref{tab:supp_anyprompt}). On all 15 tasks, including MIRACL, it scores 71.88 with default and 71.89 with paraphrased instructions.


\textbf{Task-dependent loss and negatives.}
To isolate the effect of our training objective, we compare the full recipe against two ablated variants under identical initialization, training samples, and sample ordering (Fig.~\ref{fig:ablation}). In the first variant (without task-dependent loss), closed-set tasks ($\mathcal{K}{=}\mathcal{A}$) compute the softmax across the entire batch and graded tasks fall back to standard InfoNCE (Eq.~\ref{eq:retrieval}); in the second (without task-dependent negatives), tasks outside $\mathcal{K}{=}\mathcal{A}$ rely solely on in-batch negatives ($\mathcal{O}_i=\emptyset$). Removing either component degrades performance.


\begin{table*}[t]
\centering
\small
\caption{\textbf{Component ablations of a 2B model.} We train every variant from Qwen3.5-2B with a global batch of 128
for 20,000 iterations. Each row of the lower block
removes one component of the full recipe. Avg: mean over 100 tasks; Agent: MMEB-V3 tool, GUI and memory; Held-out: the world-model, VLA and
fine-grained visual test sets of Fig.~\ref{fig:heldout}.}
\label{tab:ablation}
\setlength{\tabcolsep}{3pt}
\resizebox{\ifdim\width>\linewidth\linewidth\else\width\fi}{!}{%
\begin{tabular}{lccccccc}
\toprule
\textbf{Variant} & \textbf{Avg} & \textbf{MMEB-V2} & \textbf{V3 text} & \textbf{Agent} & \textbf{MTEB/RTEB} & \textbf{MVEB} & \textbf{Held-out} \\
\midrule
\rowcolor{plmteal}Full recipe & 54.35 & 69.20 & 49.13 & 44.78 & 67.27 & 87.63 & 54.72 \\
\midrule
No instruction pools & 53.72 & 69.06 & 49.50 & 43.47 & 67.10 & 87.10 & 54.82 \\
No mined negatives & 53.16 & 69.00 & 49.36 & 42.63 & 66.96 & 87.65 & 53.52 \\
No dataset-provided negatives & 56.02 & 69.28 & 48.16 & 48.73 & 66.98 & 88.41 & 54.02 \\
No focal weighting & 55.16 & 70.05 & 50.09 & 45.95 & 67.22 & 88.38 & 54.99 \\
Fixed temperature & 54.49 & 69.50 & 50.13 & 44.76 & 67.25 & 87.48 & 54.84 \\
\bottomrule
\end{tabular}}
\end{table*}

\textbf{Component ablations.}
We also train a 2B model with the full recipe and with one component removed at a time, from the same initialization
and on the same training samples in the same order (Tab.~\ref{tab:ablation}).
Removing the mined negatives lowers the average most (53.16 \vs 54.35), followed by removing the instruction pools
(53.72); without the mined negatives, the agent and held-out scores fall most (42.63 and 53.52 \vs 44.78 and 54.72),
and without the instruction pools, the agent score falls to 43.47 and MVEB from 87.63 to 87.10.
Removing the dataset-provided negatives, the focal weighting or the learned temperature does not lower the average at
this scale; without the dataset-provided negatives, the agent score rises (48.73) while MMEB-V3 text and the held-out
score fall (48.16 and 54.02).

\textbf{Model size.}
\label{sec:scaling}
To test whether our recipe benefits from larger backbones, we train it on Qwen3.5-2B, -9B, -35B-A3B and
-122B-A10B~\citep{qwenteam2026qwen35} with the same training samples in the same order (the 122B model with half the
learning rate).
Scores rise with model size at every iteration (Fig.~\ref{fig:scaling} in Sec.~\ref{sec:supp_results}): after 30k
iterations, the
quick-evaluation score grows from 63.3 (2B) and 68.7 (9B) to 69.9 (35B-A3B) and 71.4 (122B-A10B).
On 90 tasks from six suites, the 122B model leads \ours on four of the six suites (Tab.~\ref{tab:scaling}).
Averaged over these suites, the score rises from 67.94 (2B) and 70.78 (9B) to 72.27 (\ours) and 73.07 (122B-A10B),
with the largest gains from 2B to 122B-A10B on MMEB-V2 and MMEB-V3 text (+7.3 and +7.2), while RTEB changes little
beyond 9B.
The recipe thus keeps improving with backbone size up to 122B-A10B; from 35B-A3B to 122B-A10B, the agent score rises
most (48.82 to 50.91), followed by MTEB (68.10 to 70.01) and MMEB-V3 text (57.07 to 58.17), while on RTEB and MVEB the 122B model stays slightly below \ours (87.05 and 92.24 \vs 87.39
and 92.46).

\section{Conclusion}
\label{sec:conclusion}

We introduced \method{}, a sparse MoE embedder that unifies open-corpus retrieval and Jev-style decision making through task-dependent contrastive learning, diverse instruction pools, and listwise query formatting. Among models with 2--3B active parameters, \ours leads on most evaluation suites and decision benchmarks, outperforms all baselines across our held-out perception and embodied test sets, and preserves its accuracy under unseen instruction paraphrases. Extending this robustness to arbitrary, open-ended user prompts remains future work.

\nocite{khazane2026intelligentembeddingpruninglargescale}
\nocite{zhang2026miso}

\bibliographystyle{assets/plainnat}
\bibliography{references}

\clearpage
\beginappendix
\renewcommand{\ours}{\textup{\textsc{Any\-Contrast}}-A3B\xspace}

\section{Implementation Details}
\label{sec:supp_impl}

\begin{wraptable}[20]{r}{0.5\textwidth}
\captionsetup{aboveskip=0pt}   
\centering
\footnotesize
\setlength{\tabcolsep}{3pt}
\caption{\textbf{Training configuration of \ours.}}
\label{tab:supp_hparams}
\begin{tabular}{@{}>{\raggedright\arraybackslash}p{0.30\linewidth}>{\raggedright\arraybackslash}p{0.66\linewidth}@{}}
\toprule
Backbone & Qwen3.5-35B-A3B~\citep{qwenteam2026qwen35} ($\approx$35.95B total, 3.1B active) \\
Embedding & \texttt{<emb>} hidden state, 2,048-d, $\ell_2$-normalized \\
LoRA & rank 64, scale 128, dropout 0.05, one per routed expert \\
Trainable parameters & $\approx$3.79B ($\approx$180M per token) \\
Router & frozen, no auxiliary routing loss \\
Optimizer & AdamW, $(\beta_1,\beta_2){=}(0.9,0.98)$, $\epsilon{=}10^{-8}$, weight decay 0.01, gradient clipping at
global norm 1.0 \\
Learning rate & peak $5{\times}10^{-5}$, 100 warmup iterations, cosine to $5{\times}10^{-6}$ at iteration 62,200;
restart with a fresh optimizer, peak $5{\times}10^{-6}$, 100 warmup iterations, cosine to $5{\times}10^{-7}$ \\
Temperatures $\rho_g$ (Eq.~\ref{eq:temperature}) & $10\times$ learning rate, no weight decay \\
Global batch & 512 samples of one task \\
Iterations / samples & 74,559 / 38.17M \\
Inputs & $\le$2,048 tokens; images 128--768 visual tokens; videos 8 frames at 2\,fps, $\le$1.2k visual tokens \\
Precision & bf16, fp32 master weights and gradients \\
Hardware & 64 H200 (8 nodes), Megatron Core~\citep{megatron}, expert parallelism 64 \\
\bottomrule
\end{tabular}
\end{wraptable}
\textbf{Training schedule.}
After iteration 62,200, we restart the learning rate (Tab.~\ref{tab:supp_hparams}) and train on a replay of the
mixture of Sec.~\ref{sec:supp_data} plus six additional tasks.
We report the final checkpoint, except for the paraphrase-robustness results (Tab.~\ref{tab:supp_anyprompt}) and the MMEB-V2 video cells of \ours, from iteration 62,200.

\textbf{Replay and additional tasks.}
The replay reuses $0.19\times$ the pre-restart samples of each of the 361 tasks; we draw 21 tasks at a higher rate,
and the 16 MRMR-related tasks keep their pre-restart share (at most 10 epochs in total).
The six additional tasks (2.9\% of post-restart samples) are preprint clustering (four tasks), tool retrieval on the MMEB-V3 tool corpus (one task) and narrative retrieval in the MMEB-V3 memory-task format (one task),
whose negatives come from other stories with the time and place of the positive.
On 17 retrieval tasks of the replay, an auxiliary term distills Qwen3-VL-Reranker-8B scores~\citep{li2026qwen3vlembedding}.

\textbf{Router and adapters.}
We freeze the router, which matches a trained one on this backbone~\citep{cui2026moemb}.
At export, we merge the LoRA adapters into the base weights, so \ours keeps the architecture and per-token compute of
its backbone, with no added parameters at inference.

\textbf{Global batch.}
In-batch candidates come from the whole global batch: we all-gather query and positive embeddings with gradients
across GPUs, and the explicit negatives of a sample stay on its GPU.

\textbf{Input template.}
Inputs use the backbone's chat template: the system turn holds the instruction; the user turn holds the image or video
(if any), the text and the suffix ``Summarize the above content in one word:''; the assistant turn holds only the
\texttt{<emb>} token.
Queries use their task instruction (Sec.~\ref{sec:supp_data}); candidates use ``Represent the given X.'' (X: image,
video, document page or text).
For page retrieval, a fixed 27\% of the training queries use the MMEB-V2 visual-document instruction (``Find a document image that matches the given query.'') instead of the task instruction.

\textbf{Input resolution and length.}
Images keep their aspect ratio, with sides resized to multiples of 32 pixels and an area of $128\cdot32^2$ to
$768\cdot32^2$ pixels; video frames have at most $300\cdot32^2$ pixels.
Inputs have at most 2,048 tokens.

\section{Objective Details}
\label{sec:supp_objective}
\begin{table}[t]
\centering
\begin{minipage}[t]{0.485\textwidth}
\vspace{0pt}
\captionsetup{aboveskip=0pt}
\centering
\footnotesize
\setlength{\tabcolsep}{3pt}
\caption{\textbf{Near-duplicate thresholds and temperature groups.} Each temperature group learns one logit scale
(Eq.~\ref{eq:temperature}). Tasks: number of tasks per group; $\omega_t$, $\omega_q$: target and query cosine thresholds of mask rule (4); --: threshold
not used. Short answer: image question answering with short answer targets.}
\label{tab:supp_neardup}
\renewcommand{\arraystretch}{1.3}
\begin{tabular*}{\linewidth}{@{\extracolsep{\fill}}llrcc@{}}
\toprule
\textbf{Group} & \textbf{Temperature group} & \textbf{Tasks} & $\boldsymbol{\omega_t}$ & $\boldsymbol{\omega_q}$ \\
\midrule
Text & text & 107 & 0.95 & 0.95 \\
Image & image & 56 & 0.97 & 0.97 \\
Short answer & image & 18 & -- & 0.97 \\
Video & video & 34 & 0.97 & 0.97 \\
Visual document & visual document & 6 & -- & 0.97 \\
Agent & agent & 39 & 0.97 & 0.97 \\
Label & classification & 101 & -- & -- \\
\midrule
\textbf{All} & & 361 & & \\
\bottomrule
\end{tabular*}
\end{minipage}\hfill
\begin{minipage}[t]{0.485\textwidth}
\vspace{0pt}
  \centering
  \includegraphics[width=0.9\linewidth]{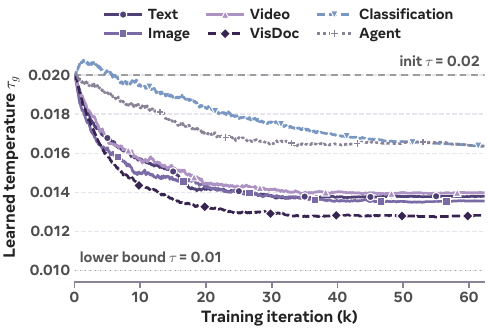}
  \captionof{figure}{Learned temperatures fall for all six task groups, most for visual documents and least for
  classification and agent data.
  Dashed line: initial value 0.02.}
  \label{fig:temperature}
\end{minipage}
\end{table}

Each global batch holds 512 samples of one task and uses its objective, temperature group and mask rules.

\textbf{Negatives per sample.}
We set the number $K_i$ of explicit negatives (Eq.~\ref{eq:retrieval}) to 1 by default, $2\le K_i\le7$ on 69
tasks and $K_i=0$ on the 102 tasks without per-sample negatives.
We pad missing negatives with positives of other samples of the task or, if $\mathcal{K}{=}\mathcal{A}$, with masked
copies of the correct option up to the task's largest number of options (Fig.~\ref{fig:taskdep}b).

\textbf{False-negative masks.}
We apply rules (1)--(4), the four parts of $\mathcal{M}_i$ in Eq.~\ref{eq:masks}, in order and compute all mask
similarities without gradient.
\textbf{(1) Identity.}
Item identifiers combine the task name with the mining identifier or, otherwise, a hash of the text and media.
We mask in-batch positives sharing the identifier of $t_i$ and negatives sharing the identifier of any in-batch
positive, and count duplicate in-batch positives and repeated negatives of a sample once.
\textbf{(2) Margin.}
Following Qwen3-Embedding~\citep{qwen3embedding}, we mask a candidate $c$ if $q_i^{\top}c>q_i^{\top}t_i+\delta$, with a
cosine gap $\delta=0.1$ independent of the logit scale $s_g$.
The 34 tasks whose candidates form a closed label set use no margin, and negatives that the dataset marks as wrong are
exempt.
The margin still applies to mined and padding negatives and to negatives from other samples of the same video or
document, and on 126 tasks to every negative.
\textbf{(3) Identical queries.}
On 40 tasks with recurring queries and on page retrieval of two public visual-document releases, samples with identical
normalized query text and media are not negatives for each other (Fig.~\ref{fig:taskdep}a).
\textbf{(4) Near-duplicates.}
From step 1,000, with the per-group thresholds of Tab.~\ref{tab:supp_neardup}, we mask an in-batch positive $t_j$
($j\neq i$) if $t_i^{\top}t_j\ge\omega_t$ or $q_i^{\top}q_j\ge\omega_q$, and a negative $n_{ik}$ if
$t_i^{\top}n_{ik}\ge\omega_t$ unless the dataset marks it as wrong.
It masks at most 16 candidates per sample.

\textbf{Symmetric and asymmetric loss.}
A task is asymmetric if at least 5\% of its sampled targets repeat, its targets are short answers (a median of at most
six words), or we mark it by hand.
All tasks with $\mathcal{K}{=}\mathcal{A}$ or $\mathcal{K}{=}\mathcal{Y}$ and 75 tasks with
$\mathcal{K}{=}\mathcal{D}$ are asymmetric.
The other 197 contrastive tasks are symmetric and add the reverse term of Eq.~\ref{eq:direction}:
\begin{equation}
\ell^{t\to q}_i=-\log\frac{e^{s_g t_i^{\top}q_i}}{\sum_{j\in\mathcal{C}'_i}e^{s_g t_i^{\top}q_j}},
\label{eq:supp_t2q}
\end{equation}
where $\mathcal{C}'_i$ ($i\in\mathcal{C}'_i$) indexes the in-batch queries $q_j$ left after mask rules (1)--(4), keeping
duplicate positives.

\textbf{Per-task losses.}
The 48 tasks that list options or labels in the query use $\mathcal{K}{=}\mathcal{A}$, with stop-gradient through the
option embeddings; the 36 tasks with label targets but no per-sample list use $\mathcal{K}{=}\mathcal{Y}$.
All other contrastive tasks, including four classification tasks with per-sample wrong labels, use
$\mathcal{K}{=}\mathcal{D}$.
The five graded tasks use CoSENT (Eq.~\ref{eq:cosent}) with $\tau_c=0.05$ and $\mu=0.8$.
Ten tasks with $\mathcal{K}{=}\mathcal{D}$ and hierarchical labels or near-identical targets add an auxiliary term
with weight 0.1, warmed up over 10\% of training: a softmax of sample $i$ over its positive and its negatives $n_{ik}$.

\textbf{Grouped learnable temperatures.}
Each of the six temperature groups (Tab.~\ref{tab:supp_neardup}) has its own logit scale within a fixed range, following
learned~\citep{radford2021clip,zhai2023siglip} and task- or modality-specific
temperatures~\citep{jian2025rzenembed,chen2026e5omni}:
\begin{equation}
s_g=S_0\exp\!\big(\beta\tanh(\rho_g/\beta)\big),\qquad \tau_g=1/s_g,
\label{eq:temperature}
\end{equation}
with base scale $S_0=50$, limit $\beta=\ln 2$ and learnable $\rho_g$ initialized at $0$
(Fig.~\ref{fig:temperature}).

\textbf{Focal weights.}
We extend the query-level focal weighting~\citep{lin2017focal} of Ovis-Embedding~\citep{ovis2026embedding} with a minimum weight $\eta$.
With the probability $p_i=e^{-\ell^{q\to t}_i}$ of the positive and $u_i=\max\big((1-p_i)^{\gamma},\eta\big)$, we
weight the per-sample losses in the batch mean of Sec.~\ref{sec:objective}:
\begin{equation}
\mathcal{L}_{\mathrm{ret}}=\frac{1}{N}\sum_{i=1}^{N}w_i\,\ell_i,\qquad
w_i=\sg\!\Big[\frac{N\,u_i}{\sum_{i'=1}^{N}u_{i'}}\Big],
\label{eq:focal}
\end{equation}
with stop-gradient $\sg$, $\gamma=0.5$ and $\eta=0.05$.
We compute $p_i$ after all masks and apply the weights to $\mathcal{L}_{\mathrm{ret}}$ only, with $w_i=1$ on tasks with
$\mathcal{K}{=}\mathcal{A}$.
Over training, the effective sample size of $w_i$ falls from 0.759 to 0.368 of the batch.

\section{Additional Results}
\label{sec:supp_results}

\subsection{Robustness to instruction paraphrases}
\label{sec:supp_anyprompt_test}
\begin{wraptable}[18]{r}{0.5\textwidth}
\captionsetup{aboveskip=0pt}
\centering
\caption{\textbf{Robustness to unseen paraphrases of the task instruction.} Paraphrased: mean over four held-out
paraphrases; Fig.~\ref{fig:anyprompt} plots the mean drop. \ours is evaluated at an intermediate checkpoint of the same
training run. Bold: paraphrase drops closest to zero in each of the two task sets.}
\label{tab:supp_anyprompt}
\setlength{\tabcolsep}{3pt}
\resizebox{\ifdim\width>\linewidth\linewidth\else\width\fi}{!}{%
\begin{tabular}{lcccc}
\toprule
& \multicolumn{2}{c}{\textbf{Score}} & \multicolumn{2}{c}{\textbf{Paraphrase drop}} \\
\cmidrule(lr){2-3}\cmidrule(lr){4-5}
\textbf{Model} & \textbf{Default} & \textbf{Paraphrased} & \textbf{Mean} & \textbf{Worst} \\
\midrule
\rowcolor{plmgray}\multicolumn{5}{l}{\textit{14 tasks}} \\
\rowcolor{plmteal}\textbf{\ours} & 72.20 & 72.21 & \textbf{0.00} & \textbf{0.13} \\
\rowcolor{plmteal}Earlier checkpoint (fixed instr.) & 73.61 & 73.69 & $-$0.08 & 1.06 \\
Qwen3-VL-Emb-2B & 66.44 & 65.61 & 0.83 & 2.68 \\
Ovis-VL-Emb-2B & 69.42 & 68.92 & 0.50 & 1.91 \\
WeMM-Emb-2B & 71.30 & 68.58 & 2.73 & 4.51 \\
UME-R1-2B & 45.26 & 45.56 & $-$0.30 & 2.96 \\
\midrule
\rowcolor{plmgray}\multicolumn{5}{l}{\textit{12 MMEB tasks}} \\
\rowcolor{plmteal}\textbf{\ours} & 70.82 & 70.84 & \textbf{$\boldsymbol{-}$0.02} & \textbf{0.14} \\
BToks-2B\textsuperscript{$\ddagger$} & 58.08 & 53.93 & 4.15 & 6.51 \\
VLM2Vec-V2-2B & 50.14 & 46.56 & 3.58 & 6.71 \\
PLUME-2B & 55.12 & 53.02 & 2.10 & 4.36 \\
\bottomrule
\end{tabular}}
\end{wraptable}

We run the paraphrase test of Sec.~\ref{sec:anyprompt_eval} on 15 tasks: image (ImageNet-1K, ObjectNet, CIRR, EDIS,
OK-VQA), video (UCF101, MSR-VTT, ActivityNet), visual document (ViDoRe arXivQA), GUI (GAE-Bench), tool (ToolBench)
and text tasks (NanoMSMARCO, NanoNQ, SciFact, MIRACL).
Tab.~\ref{tab:supp_anyprompt} shows all but MIRACL (14 tasks) and compares \ours with the three MMEB-only baselines
of Sec.~\ref{sec:anyprompt_eval} on 12 MMEB tasks.
The default instruction is that of the matching training task (native on EDIS and ActivityNet); the four paraphrases
are LLM-written and appear in no instruction pool.
We report the mean drop from the default score over the four paraphrases and the drop under the worst paraphrase,
selected on half of the queries and scored on the rest.
In this test, UME-R1-2B embeds without generating reasoning text.
On all 15 tasks, \ours scores 71.88 with default instructions and 71.89 with paraphrases.

\subsection{Comparison with larger models}
\suppressfloats   
\begin{table}[t]
\centering
\begin{minipage}[t]{0.485\textwidth}
\vspace{0pt}
  \centering
  \includegraphics[width=0.78\linewidth]{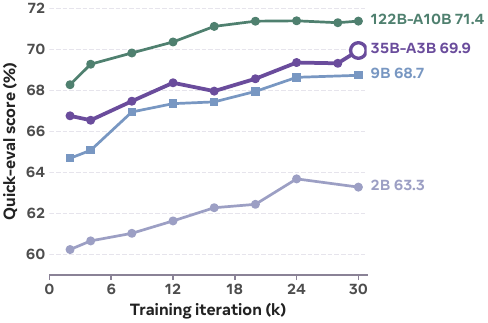}
  \captionof{figure}{\textbf{Scores rise with model size at every iteration.}
  Quick-evaluation score of our recipe on Qwen3.5 backbones from 2B to 122B-A10B: 19 tasks
  of MMEB-V2 (8), MMEB-V3 (7) and MTEB (4), averaged over 16 task families (the three tool and the two NanoBEIR tasks
  form one family each). Hollow marker: the final checkpoint of \ours.}
  \label{fig:scaling}
\end{minipage}\hfill
\begin{minipage}[t]{0.485\textwidth}
\vspace{0pt}
\captionsetup{aboveskip=0pt}
\centering
\small
\caption{\textbf{Scores by model size} on 90 tasks of Tab.~\ref{tab:overview}. Agent: tool, GUI and memory;
Avg: mean of the six suites; 2B, 9B, 122B: 30k iterations; 35B: \ours.}
\label{tab:scaling}
\renewcommand{\arraystretch}{1.62}
\begin{tabular*}{\linewidth}{@{\extracolsep{\fill}}lcccc@{}}
\toprule
\textbf{Suite} & \textbf{2B} & \textbf{9B} & \textbf{35B} & \textbf{122B} \\
\midrule
MMEB-V2 (16) & 72.79 & 76.90 & 79.78 & 80.05 \\
MMEB-V3 text (10) & 50.95 & 56.03 & 57.07 & 58.17 \\
Agent (47) & 46.16 & 47.33 & 48.82 & 50.91 \\
MTEB (12) & 64.26 & 67.49 & 68.10 & 70.01 \\
RTEB (3) & 84.44 & 87.19 & 87.39 & 87.05 \\
MVEB (2) & 89.05 & 89.73 & 92.46 & 92.24 \\
\midrule
\textbf{Avg} & 67.94 & 70.78 & 72.27 & 73.07 \\
\bottomrule
\end{tabular*}
\end{minipage}

\end{table}

\begin{table*}[t]
\centering
\footnotesize
\caption{\textbf{Results across benchmark suites, all model sizes.} The rows of \cref{tab:overview} plus larger models, grouped by training data and active parameters. (n): number of tasks; marks as in \cref{tab:overview}. Bold: best; underline: second best.}
\label{tab:supp_overview}
\setlength{\tabcolsep}{4pt}
\resizebox{\ifdim\width>\textwidth\textwidth\else\width\fi}{!}{%
\begin{tabular}{lccccccccccc}
\toprule
\multirow{2}{*}{\textbf{Model}} & \textbf{Act./Tot.} & \textbf{MMEB-V2} & \multicolumn{2}{c}{\textbf{MMEB-V3}\textsuperscript{H}} & \textbf{MTEB}\textsuperscript{H} & \textbf{RTEB}\textsuperscript{H} & \textbf{MVEB} & \textbf{MRMR}\textsuperscript{H} & \textbf{MMLU-Pro}\textsuperscript{H} & \textbf{MMMU-Pro}\textsuperscript{H} & \multirow{2}{*}{\textbf{Avg}} \\
\cmidrule(lr){4-5}
 & \textbf{(B)} & (78) & Text (53) & Agent (47) & (41) & (17) & (19) & (11) & & & \\
\midrule
\rowcolor{plmgray}\multicolumn{12}{c}{\textbf{Trained only on public MMEB training data}} \\
\multicolumn{12}{l}{\textbf{\textit{$\sim$2--3B active parameters}}} \\
\hspace{1em}MMEmb-R1-2B & 2.1/2.1 & 68.3\textsuperscript{P} & -- & -- & -- & -- & -- & -- & -- & -- & -- \\
\hspace{1em}RIME-2B & 2.2/2.2 & 64.01\textsuperscript{S} & -- & -- & -- & -- & -- & 41.45 & -- & -- & -- \\
\hspace{1em}PLUME-2B & 2.2/2.2 & 61.6\textsuperscript{P} & -- & -- & -- & -- & -- & 39.94 & -- & -- & -- \\
\hspace{1em}UME-R1-2B & 2.2/2.2 & 61.26\textsuperscript{S$\ast$} & -- & -- & -- & -- & 51.50\textsuperscript{O} & 40.03 & -- & -- & -- \\
\hspace{1em}VLM2Vec-V2-2B & 2.2/2.2 & 59.01\textsuperscript{O$\ast$} & 25.75 & -- & 51.33 & 36.81 & 44.87\textsuperscript{O} & 28.09 & 12.57 & n/a & -- \\
\hspace{1em}BToks-2B (paper)\textsuperscript{$\circ$} & 2.2/2.2 & 59.0\textsuperscript{P} & -- & -- & -- & -- & -- & -- & -- & -- & -- \\
\hspace{1em}MoEMB-A3B\textsuperscript{$\dagger$} & 3.1/35 & 70.71\textsuperscript{H} & 42.49 & 36.85 & 64.66 & 62.66 & 54.67\textsuperscript{H} & 40.74 & \underline{52.73} & \underline{39.72} & 53.25 \\
\rowcolor{plmgray}\multicolumn{12}{c}{\textbf{Trained with external data}} \\
\multicolumn{12}{l}{\textbf{\textit{$\sim$2--3B active parameters}}} \\
\hspace{1em}WeMM-Emb-2B & 2.2/2.2 & 77.94\textsuperscript{S} & 46.78 & 45.45 & 66.73 & 59.96 & \underline{64.71}\textsuperscript{H} & 51.86 & 23.92 & 25.27 & \underline{59.06} \\
\hspace{1em}Ovis-VL-Emb-2B & 2.0/2.0 & 77.46\textsuperscript{S} & 42.59 & 41.77 & 64.36 & 67.05 & 60.49\textsuperscript{H} & 50.91 & 22.35 & 23.47 & 57.80 \\
\hspace{1em}Qwen3-VL-Emb-2B & 2.1/2.1 & 73.25\textsuperscript{S} & 40.32 & 40.10 & 67.59 & 60.96 & 58.15\textsuperscript{O} & 50.54 & 18.52 & 23.08 & 55.84 \\
\hspace{1em}BToks-2B\textsuperscript{$\ddagger$} & 2.1/2.1 & 68.29\textsuperscript{S} & 34.98 & -- & 59.65 & 47.37 & -- & 43.49 & 20.27 & n/a & -- \\
\hspace{1em}UEmbed-2B (dense) & 2.2/2.2 & 66.49\textsuperscript{S} & 44.19\textsuperscript{S} & 36.34\textsuperscript{S} & 64.51 & 58.21 & 53.70\textsuperscript{H} & 47.08 & 18.17 & 20.76 & 52.93 \\
\rowcolor{plmteal}\hspace{1em}\textbf{\ours} & 3.1/35 & 78.17 & \textbf{52.23} & 48.82 & \textbf{70.80} & \underline{70.81} & 63.79 & \textbf{62.66} & \textbf{54.04} & \textbf{41.83} & \textbf{63.90} \\
\multicolumn{12}{l}{\textbf{\textit{4--7B active parameters}}} \\
\hspace{1em}Ovis-Omni-Emb-3B & 4.7/4.7 & 75.58\textsuperscript{S} & 47.15\textsuperscript{S} & 45.52\textsuperscript{S} & -- & -- & -- & -- & -- & -- & -- \\
\hspace{1em}e5-omni-3B\textsuperscript{$\circ$} & 4.7/4.7 & 63.59\textsuperscript{O} & 27.24\textsuperscript{O} & 36.85\textsuperscript{O} & 59.70\textsuperscript{O} & -- & 48.42\textsuperscript{O} & -- & -- & -- & -- \\
\hspace{1em}Omni-Embed-Nemotron-3B\textsuperscript{$\circ$} & 4.7/4.7 & 52.04\textsuperscript{O} & 39.13\textsuperscript{O} & 36.53\textsuperscript{O} & -- & -- & 35.85\textsuperscript{O} & -- & -- & -- & -- \\
\multicolumn{12}{l}{\textbf{\textit{$\geq$8B active parameters}}} \\
\hspace{1em}WeMM-Emb-9B & 9.4/9.4 & \underline{80.58}\textsuperscript{S} & \underline{49.63} & \underline{50.39} & \underline{69.89}\textsuperscript{$\ast$} & 65.93 & \textbf{65.66}\textsuperscript{H} & \underline{58.63} & 49.54 & 37.02 & -- \\
\hspace{1em}Ovis-VL-Emb-9B & 9.0/9.0 & \textbf{81.13}\textsuperscript{S} & 47.66 & \textbf{51.32} & 66.47 & \textbf{72.09}\textsuperscript{$\ast$} & 61.04\textsuperscript{H} & 57.61 & 40.73 & 36.87 & -- \\
\hspace{1em}Qwen3-VL-Emb-8B & 8.1/8.1 & 77.82\textsuperscript{S} & 43.01 & 39.72 & 69.45 & 66.00 & 60.85\textsuperscript{O} & 54.24 & 26.93 & 31.79 & 58.73 \\
\bottomrule
\end{tabular}}
\end{table*}

\begin{table*}[tp]
\centering
\footnotesize
\caption{\textbf{MMEB-V2 by leaderboard category, all model sizes.} Columns of \cref{tab:mmeb_v2}; rows grouped by training data and active parameters (Act.\ --: not disclosed). Marks as in \cref{tab:overview}. Bold: best; underline: second best, within each group.}
\label{tab:supp_mmeb_v2}
\setlength{\tabcolsep}{2.4pt}
\renewcommand{\arraystretch}{0.86}
\resizebox{\ifdim\width>\textwidth\textwidth\else\width\fi}{!}{%
\begin{tabular}{lccccccccccccccccc}
\toprule
\multirow{2}{*}{\textbf{Model}} & \textbf{Act.} & \multicolumn{5}{c}{\textbf{Image}} & \multicolumn{5}{c}{\textbf{Video}} & \multicolumn{5}{c}{\textbf{Visual Document}} & \multirow{2}{*}{\textbf{All}} \\
\cmidrule(lr){3-7}\cmidrule(lr){8-12}\cmidrule(lr){13-17}
 & \textbf{(B)} & CLS & QA & RET & GD & \textbf{Ov} & CLS & QA & RET & MRT & \textbf{Ov} & V1 & V2 & VR & OOD & \textbf{Ov} & \\
\midrule
\textbf{\# Datasets}$\rightarrow$ & & 10 & 10 & 12 & 4 & 36 & 5 & 5 & 5 & 3 & 18 & 10 & 4 & 6 & 4 & 24 & 78 \\
\midrule
\rowcolor{plmgray}\multicolumn{18}{c}{\textbf{Trained only on public MMEB training data}} \\
\multicolumn{18}{l}{\textbf{\textit{$\sim$2--3B active parameters}}} \\
\hspace{1em}MMEmb-R1-2B\textsuperscript{P} & 2.1 & 63.5 & 73.7 & 70.2 & 89.8 & 71.5 & 59.8 & 60.3 & 50.6 & 49.2 & \underline{55.6} & 82.0 & 55.7 & 80.7 & 56.7 & 73.2 & 68.3 \\
\hspace{1em}RIME-2B\textsuperscript{S} & 2.2 & 68.06 & 64.35 & 69.84 & 82.12 & 69.19 & 48.16 & 52.10 & 33.64 & 39.25 & 43.73 & 76.37 & 51.35 & 81.68 & 63.90 & 71.45 & 64.01 \\
\hspace{1em}ReLoop-UME-2B\textsuperscript{P\,$\P$} & 2.2 & 67.4 & 63.5 & 69.8 & 83.9 & 68.9 & 44.2 & 46.3 & 33.6 & 36.5 & 40.5 & 76.9 & 46.5 & 83.5 & 65.3 & 71.5 & 63.2 \\
\hspace{1em}UMER-E-2B\textsuperscript{P} & 2.2 & 64.4 & 64.9 & 70.2 & 78.4 & 68.0 & 43.0 & 50.6 & 34.7 & 32.8 & 41.1 & 76.1 & 50.1 & 82.8 & \underline{68.3} & 72.2 & 63.1 \\
\hspace{1em}PLUME-2B\textsuperscript{P} & 2.2 & 66.5 & 59.2 & 67.6 & 79.7 & 66.3 & 45.0 & 52.3 & 33.5 & 46.7 & 44.1 & 72.1 & 49.8 & 78.1 & 57.4 & 67.5 & 61.6 \\
\hspace{1em}UME-R1-2B\textsuperscript{S} & 2.2 & 64.81 & 62.78 & 67.62 & 77.17 & 66.56 & 44.32 & 50.95 & 32.93 & 39.70 & 42.23 & 72.40 & 46.16 & 79.22 & -- & -- & 61.26\textsuperscript{$\ast$} \\
\hspace{1em}VLM2Vec-V2-2B\textsuperscript{O} & 2.2 & 62.93 & 56.42 & 69.60 & 77.12 & 64.92 & 39.24 & 34.66 & 28.38 & 37.55 & 34.67 & 74.39 & 44.61 & 79.33 & -- & -- & 59.01\textsuperscript{$\ast$} \\
\hspace{1em}BToks-2B (paper)\textsuperscript{P\,$\circ$} & 2.2 & 64.3 & 59.8 & 68.8 & 77.4 & 66.0 & 43.7 & 47.0 & 33.0 & 33.6 & 39.9 & 71.1 & 38.6 & 81.3 & 38.1\textsuperscript{$\circ$} & 62.7\textsuperscript{$\circ$} & 59.0\textsuperscript{$\circ$} \\
\hspace{1em}VLM2Vec-V1-2B\textsuperscript{O} & 2.2 & 58.61 & 49.16 & 65.02 & 73.05 & 59.73 & 33.27 & 30.66 & 20.45 & 30.67 & 28.55 & 20.59 & 13.18 & 52.23 & -- & -- & 43.81\textsuperscript{$\ast$} \\
\hspace{1em}MoEMB-A3B\textsuperscript{H\,$\dagger$} & 3.1 & 62.62 & \textbf{74.67} & 72.31 & \underline{91.42} & 72.40 & 58.20 & \textbf{66.91} & 47.09 & 45.32 & 55.39 & \textbf{85.19} & \underline{62.16} & \textbf{88.30} & \textbf{70.51} & \textbf{79.68} & \underline{70.71} \\
\multicolumn{18}{l}{\textbf{\textit{4--7B active parameters}}} \\
\hspace{1em}MMEmb-R1-4B\textsuperscript{P} & 4.4 & 67.7 & 74.2 & 74.5 & \textbf{94.9} & \textbf{74.8} & \textbf{60.7} & 61.1 & \textbf{51.6} & \textbf{50.6} & \textbf{56.6} & 83.0 & 60.6 & 83.7 & 66.6 & 76.7 & \textbf{71.2} \\
\hspace{1em}UniME-R1-2B\textsuperscript{S\,$\diamond$} & 6.6 & 67.44 & 73.59 & 73.24 & 88.55 & 73.43 & 56.18 & \underline{66.82} & 42.03 & 49.42 & 54.08 & \underline{83.42} & 53.22 & 87.08 & 67.78 & 76.69 & 69.97 \\
\multicolumn{18}{l}{\textbf{\textit{$\geq$8B active parameters or undisclosed}}} \\
\hspace{1em}UniME-R1-4B\textsuperscript{S\,$\diamond$} & 8.9 & 67.42 & \underline{74.38} & \underline{75.13} & 88.75 & 74.29 & 55.20 & 66.14 & 41.03 & 47.44 & 53.01 & 82.89 & 57.12 & \underline{88.12} & 67.85 & \underline{77.39} & 70.34 \\
\hspace{1em}MMEmb-R1-7B\textsuperscript{P} & 8.3 & \underline{68.1} & 71.8 & \textbf{77.7} & 87.1 & \underline{74.4} & \underline{60.2} & 56.0 & \underline{51.2} & 41.1 & 53.3 & 79.6 & \textbf{65.3} & 84.7 & 58.0 & 74.9 & 69.7 \\
\hspace{1em}RIME-7B\textsuperscript{S} & 8.3 & \textbf{70.33} & 71.66 & 73.21 & 86.33 & 73.44 & 52.58 & 61.98 & 38.38 & 41.55 & 49.41 & 80.93 & 55.63 & 85.79 & 66.93 & 75.59 & 68.55 \\
\hspace{1em}Embed-RL-4B\textsuperscript{S\,$\diamond$} & 13.2 & 63.69 & 70.52 & 71.28 & 91.35 & 71.19 & 57.59 & 58.37 & 45.11 & \underline{49.52} & 52.99 & 80.24 & 53.36 & 84.88 & 67.13 & 74.74 & 68.08 \\
\hspace{1em}Embed-RL-2B\textsuperscript{S\,$\diamond$} & 10.9 & 62.84 & 67.91 & 68.64 & 90.40 & 69.24 & 57.04 & 55.93 & 45.06 & 49.36 & 52.13 & 79.95 & 51.96 & 84.61 & 65.66 & 74.06 & 66.78 \\
\hspace{1em}UME-R1-7B\textsuperscript{S} & 8.3 & 67.09 & 69.18 & 71.90 & 84.85 & 71.25 & 48.60 & 60.70 & 38.16 & 39.26 & 47.50 & 75.66 & 50.53 & 83.70 & -- & -- & 65.76\textsuperscript{$\ast$} \\
\hspace{1em}UniME-V2-7B\textsuperscript{S} & 8.0 & 65.64 & 68.66 & 73.10 & 90.85 & 71.77 & 37.16 & 50.59 & 28.93 & 39.59 & 39.01 & 61.76 & 42.00 & 70.53 & -- & -- & 60.67\textsuperscript{$\ast$} \\
\hspace{1em}VLM2Vec-V1-7B\textsuperscript{O} & 8.3 & 62.76 & 56.52 & 69.40 & 81.90 & 65.37 & 38.99 & 30.09 & 29.08 & 39.16 & 33.79 & 19.99 & 9.24 & 58.86 & -- & -- & 48.23\textsuperscript{$\ast$} \\
\rowcolor{plmgray}\multicolumn{18}{c}{\textbf{Trained with external data}} \\
\multicolumn{18}{l}{\textbf{\textit{$\sim$2--3B active parameters}}} \\
\hspace{1em}Wianmu-3B\textsuperscript{S} & 2.9 & 74.71 & 79.31 & 79.30 & 94.12 & 79.68 & 84.81 & 71.69 & 63.35 & 58.34 & 70.79 & 88.76 & 61.04 & 88.42 & 69.20 & 80.80 & 77.97 \\
\hspace{1em}WeMM-Emb-2B\textsuperscript{S} & 2.2 & 74.70 & 79.23 & 79.28 & 94.03 & 79.63 & 84.85 & 71.70 & 63.41 & 58.35 & 70.82 & 88.79 & 60.74 & 88.45 & 69.11 & 80.75 & 77.94 \\
\hspace{1em}Ovis-VL-Emb-2B\textsuperscript{S} & 2.0 & \underline{76.87} & 82.05 & 77.69 & 95.17 & 80.62 & 85.32 & 64.86 & 56.87 & 57.63 & 67.12 & 88.87 & 57.08 & 89.04 & 70.02 & 80.47 & 77.46 \\
\hspace{1em}DME-Small\textsuperscript{S} & 2.2 & 68.63 & 76.21 & 75.59 & 94.30 & 75.91 & 84.46 & 61.90 & 55.48 & 57.39 & 65.63 & 86.99 & 56.24 & 90.32 & 69.98 & 79.86 & 74.75 \\
\hspace{1em}Eddy-VL-Emb-v2\textsuperscript{S} & 2.0 & 72.45 & 74.16 & 77.70 & 93.33 & 76.99 & 80.13 & 60.40 & 53.83 & 49.78 & 62.28 & 86.97 & 59.53 & 87.99 & 68.10 & 79.51 & 74.37 \\
\hspace{1em}Qwen3-VL-Emb-2B\textsuperscript{S} & 2.1 & 70.34 & 74.27 & 74.85 & 88.55 & 74.96 & 71.94 & 64.94 & 53.88 & 53.26 & 61.87 & 84.36 & 65.34 & 86.43 & 69.41 & 79.22 & 73.25 \\
\hspace{1em}BToks-2B\textsuperscript{S\,$\ddagger$} & 2.1 & 66.33 & 68.39 & 72.60 & 89.38 & 71.55 & 69.11 & 42.32 & 40.93 & 40.80 & 49.12 & 86.39 & 53.95 & 86.51 & 66.93 & 77.77 & 68.29 \\
\hspace{1em}UEmbed-2B (dense)\textsuperscript{S} & 2.2 & 59.21 & 67.91 & 68.81 & 85.58 & 67.76 & 56.26 & 52.76 & 45.75 & 41.78 & 49.96 & 82.31 & 59.89 & 85.60 & 67.90 & 76.99 & 66.49 \\
\rowcolor{plmteal}\hspace{1em}\textbf{\ours} & 3.1 & 73.07 & 80.86 & 79.93 & \textbf{97.10} & 80.19 & 87.10 & 74.15 & 60.29 & 54.73 & 70.66 & 88.50 & 58.96 & 89.70 & 69.84 & 80.77 & 78.17 \\
\multicolumn{18}{l}{\textbf{\textit{4--7B active parameters}}} \\
\hspace{1em}WeMM-Emb-4B\textsuperscript{S} & 4.5 & 75.11 & 80.95 & 80.80 & 94.97 & 80.84 & 86.78 & 72.47 & 65.15 & 58.64 & 72.11 & 88.83 & 63.32 & 90.44 & 71.17 & 82.04 & 79.19 \\
\hspace{1em}Ovis-Omni-Emb-3B\textsuperscript{S} & 4.7 & 76.83 & 77.70 & 77.12 & 94.17 & 79.10 & 80.26 & 67.73 & 52.05 & 56.57 & 64.99 & 86.67 & 56.22 & 85.81 & 67.94 & 78.26 & 75.58 \\
\hspace{1em}e5-omni-3B\textsuperscript{O\,$\circ$} & 4.7 & 60.71 & 62.18 & 67.81 & 68.58 & 64.36 & 46.90 & 60.45 & 42.69 & 43.37 & 48.91 & 84.55 & 57.31 & 85.97 & 43.07\textsuperscript{$\circ$} & 73.45\textsuperscript{$\circ$} & 63.59\textsuperscript{$\circ$} \\
\hspace{1em}AuroLA-Omni-3B\textsuperscript{S} & 4.7 & 63.92 & 58.28 & 67.19 & 78.55 & 65.07 & 51.21 & 56.89 & 41.97 & 43.07 & 48.86 & 79.72 & 54.92 & 79.26 & 41.87 & 69.16 & 62.59 \\
\hspace{1em}Omni-Embed-Nemotron-3B\textsuperscript{O\,$\circ$} & 4.7 & 48.31 & 19.90 & 58.56 & 48.90 & 43.90 & 48.31 & 47.81 & 38.68 & 23.50 & 41.36 & 84.77 & 51.57 & 85.39 & 42.04\textsuperscript{$\circ$} & 72.27\textsuperscript{$\circ$} & 52.04\textsuperscript{$\circ$} \\
\multicolumn{18}{l}{\textbf{\textit{$\geq$8B active parameters or undisclosed}}} \\
\hspace{1em}Ovis-VL-Emb-9B\textsuperscript{S} & 9.0 & \textbf{80.11} & \textbf{86.72} & \underline{81.03} & 95.47 & \textbf{83.96} & \underline{88.41} & 72.50 & 62.61 & \textbf{64.85} & 72.90 & \textbf{91.22} & 61.00 & \underline{91.20} & 72.50 & 83.06 & \textbf{81.13} \\
\hspace{1em}WeMM-Emb-9B\textsuperscript{S} & 9.4 & 76.21 & 82.22 & \textbf{81.70} & \underline{95.62} & \underline{81.87} & 87.36 & \underline{77.69} & \underline{67.38} & 58.46 & 74.31 & 90.65 & 65.19 & 90.93 & 71.84 & \underline{83.34} & \underline{80.58} \\
\hspace{1em}DME-Large\textsuperscript{S} & -- & 75.41 & 82.92 & 79.64 & 95.20 & 81.11 & \textbf{90.15} & 75.72 & 64.49 & \underline{62.20} & \underline{74.36} & 89.10 & 61.55 & \textbf{93.82} & \textbf{75.13} & \textbf{83.36} & 80.24 \\
\hspace{1em}Octen-VL-Emb-Large\textsuperscript{S} & -- & 75.68 & \underline{84.53} & 80.62 & 94.40 & 81.86 & 87.09 & \textbf{82.14} & \textbf{68.00} & 60.36 & \textbf{75.95} & 85.90 & \underline{66.34} & 86.64 & 72.16 & 80.54 & 80.09 \\
\hspace{1em}Qwen3-VL-Emb-8B\textsuperscript{S} & 8.1 & 74.19 & 81.14 & 80.16 & 92.30 & 80.12 & 78.39 & 70.96 & 58.72 & 56.09 & 67.15 & 87.21 & \textbf{69.86} & 88.68 & \underline{73.27} & 82.36 & 77.82 \\
\hspace{1em}Seed1.6-Emb-1215\textsuperscript{S} & -- & 75.05 & 74.89 & 79.33 & 89.05 & 77.99 & 85.19 & 66.70 & 59.09 & 54.79 & 67.74 & \underline{90.90} & 60.31 & 89.96 & 71.76 & 82.38 & 76.97 \\
\hspace{1em}UEmbed-9B (dense)\textsuperscript{S} & 9.0 & 64.68 & 73.90 & 73.92 & 90.60 & 73.20 & 62.95 & 65.63 & 51.79 & 53.50 & 59.02 & 85.53 & 59.14 & 87.91 & 70.36 & 79.20 & 71.77 \\
\bottomrule
\end{tabular}}
\end{table*}

\begin{table*}[t]
\centering
\footnotesize
\caption{\textbf{MMEB-V3 text and agent subsets, all model sizes.} The rows of \cref{tab:mmeb_v3} plus larger models, grouped by training data and active parameters. Metrics as in \cref{tab:mmeb_v3}; marks as in \cref{tab:overview}. Bold: best; underline: second best.}
\label{tab:supp_mmeb_v3}
\setlength{\tabcolsep}{3pt}
\resizebox{\ifdim\width>\textwidth\textwidth\else\width\fi}{!}{%
\begin{tabular}{lcccccccccccc}
\toprule
\multirow{2}{*}{\textbf{Model}} & \multicolumn{8}{c}{\textbf{Text (nDCG@5)}} & \multicolumn{4}{c}{\textbf{Agent (hit@1)}} \\
\cmidrule(lr){2-9}\cmidrule(lr){10-13}
 & \shortstack{NanoBEIR\strut\\(13)\strut} & \shortstack{BRIGHT\strut\\(12)\strut} & \shortstack{R2MED\strut\\(8)\strut} & \shortstack{FollowIR\strut\\(3)\strut} & \shortstack{InfoSearch\strut\\(6)\strut} & \shortstack{LongEmbed\strut\\(6)\strut} & \shortstack{MultiConIR\strut\\(5)\strut} & \shortstack{\textbf{Avg}\strut\\(53)\strut} & \shortstack{Tool\strut\\(35)\strut} & \shortstack{GUI\strut\\(8)\strut} & \shortstack{Memory\strut\\(4)\strut} & \shortstack{\textbf{Avg}\strut\\(47)\strut} \\
\midrule
\rowcolor{plmgray}\multicolumn{13}{c}{\textbf{Trained only on public MMEB training data}} \\
\multicolumn{13}{l}{\textbf{\textit{$\sim$2--3B active parameters}}} \\
\hspace{1em}VLM2Vec-V2-2B & 41.24 & 5.64 & 14.52 & 28.24 & 35.41 & 16.29 & 49.96 & 25.75 & 27.74 & 30.54\textsuperscript{$\ast$} & 23.17 & -- \\
\hspace{1em}MoEMB-A3B\textsuperscript{$\dagger$} & 57.54 & 12.16 & 32.24 & 47.74 & 46.56 & 61.23 & 62.04 & 42.49 & 36.75 & 41.62 & 28.21 & 36.85 \\
\rowcolor{plmgray}\multicolumn{13}{c}{\textbf{Trained with external data}} \\
\multicolumn{13}{l}{\textbf{\textit{$\sim$2--3B active parameters}}} \\
\hspace{1em}WeMM-Emb-2B & 58.76 & \underline{21.39} & 26.54 & 50.93 & 70.71 & 61.80 & 59.71 & 46.78 & 48.49 & 37.37 & \underline{34.98} & 45.45 \\
\hspace{1em}Ovis-VL-Emb-2B & 58.63 & 12.79 & 24.76 & 47.19 & 55.69 & 56.41 & 65.83 & 42.59 & 43.80 & 38.18 & 31.14 & 41.77 \\
\hspace{1em}Qwen3-VL-Emb-2B & 58.56 & 10.33 & 23.04 & 47.81 & 47.77 & 54.47 & 62.13 & 40.32 & 43.03 & 33.05 & 28.54 & 40.10 \\
\hspace{1em}BToks-2B\textsuperscript{$\ddagger$} & 51.00 & 10.06 & 18.12 & 40.78 & 46.63 & 42.56 & 53.58 & 34.98 & 36.99 & 32.63\textsuperscript{$\ast$} & 24.57 & -- \\
\hspace{1em}UEmbed-2B (dense) & 62.37\textsuperscript{S} & 14.94\textsuperscript{S} & 25.15\textsuperscript{S} & \textbf{57.66}\textsuperscript{S} & 47.31\textsuperscript{S} & 61.10\textsuperscript{S} & 65.50\textsuperscript{S} & 44.19\textsuperscript{S} & 36.40\textsuperscript{S} & 39.09\textsuperscript{S} & 30.35\textsuperscript{S} & 36.34\textsuperscript{S} \\
\rowcolor{plmteal}\hspace{1em}\textbf{\ours} & \textbf{67.47} & 19.33 & \textbf{38.67} & 56.16 & \textbf{80.09} & \textbf{65.79} & 61.18 & \textbf{52.23} & 51.73 & \underline{45.22} & 30.52 & 48.82 \\
\multicolumn{13}{l}{\textbf{\textit{4--7B active parameters}}} \\
\hspace{1em}Ovis-Omni-Emb-3B & 61.59\textsuperscript{S} & 15.66\textsuperscript{S} & 25.68\textsuperscript{S} & 53.96\textsuperscript{S} & \underline{75.08}\textsuperscript{S} & 64.00\textsuperscript{S} & 61.73\textsuperscript{S} & 47.15\textsuperscript{S} & 47.56\textsuperscript{S} & 44.59\textsuperscript{S} & 29.44\textsuperscript{S} & 45.52\textsuperscript{S} \\
\hspace{1em}e5-omni-3B & 34.36\textsuperscript{O} & 7.21\textsuperscript{O} & 16.35\textsuperscript{O} & 37.66\textsuperscript{O} & 52.23\textsuperscript{O} & 8.30\textsuperscript{O} & 60.71\textsuperscript{O} & 27.24\textsuperscript{O} & 37.67\textsuperscript{O} & 35.56\textsuperscript{O} & 32.25\textsuperscript{O} & 36.85\textsuperscript{O} \\
\hspace{1em}Omni-Embed-Nemotron-3B & 56.92\textsuperscript{O} & 13.60\textsuperscript{O} & 17.76\textsuperscript{O} & 30.05\textsuperscript{O} & 48.37\textsuperscript{O} & 50.03\textsuperscript{O} & \textbf{69.67}\textsuperscript{O} & 39.13\textsuperscript{O} & 38.05\textsuperscript{O} & 32.04\textsuperscript{O} & 32.23\textsuperscript{O} & 36.53\textsuperscript{O} \\
\multicolumn{13}{l}{\textbf{\textit{$\geq$8B active parameters}}} \\
\hspace{1em}WeMM-Emb-9B & 61.19 & \textbf{23.09} & \underline{32.75} & \underline{56.44} & 74.70 & \underline{64.50} & 58.24 & \underline{49.63} & \underline{53.86} & 41.71 & \textbf{37.36} & \underline{50.39} \\
\hspace{1em}Ovis-VL-Emb-9B & 62.21 & 17.99 & 32.65 & 51.28 & 68.50 & 56.80 & \underline{66.87} & 47.66 & \textbf{54.09} & \textbf{47.84} & 33.99 & \textbf{51.32} \\
\hspace{1em}Qwen3-VL-Emb-8B & \underline{62.42} & 12.75 & 26.90 & 47.06 & 50.01 & 58.18 & 61.90 & 43.01 & 41.89 & 35.70 & 28.82 & 39.72 \\
\bottomrule
\end{tabular}}
\end{table*}

\begin{table*}[t]
\centering
\footnotesize
\caption{\textbf{MTEB(eng,~v2) by task type, all model sizes, with MTEB leaderboard models.} The rows of \cref{tab:mteb} plus larger models and a shaded leaderboard block. Bold: best; underline: second best, among the models we run.}
\label{tab:supp_mteb}
\setlength{\tabcolsep}{4pt}
\resizebox{\ifdim\width>\textwidth\textwidth\else\width\fi}{!}{%
\begin{tabular}{lccccccccc}
\toprule
\textbf{Model} & \shortstack{Cls\strut\\(8)\strut} & \shortstack{Clust\strut\\(8)\strut} & \shortstack{PairCls\strut\\(3)\strut} & \shortstack{Rerank\strut\\(2)\strut} & \shortstack{Retr\strut\\(10)\strut} & \shortstack{STS\strut\\(9)\strut} & \shortstack{Summ\strut\\(1)\strut} & \shortstack{Mean\strut\\(Task)\strut} & \shortstack{Mean\strut\\(Type)\strut} \\
\midrule
\rowcolor{plmgray}\multicolumn{10}{c}{\textbf{Trained only on public MMEB training data}} \\
\multicolumn{10}{l}{\textbf{\textit{$\sim$2--3B active parameters}}} \\
\hspace{1em}VLM2Vec-V2-2B & 67.51 & 43.53 & 59.09 & 40.70 & 33.34 & 66.58 & 24.90 & 51.33 & 47.95 \\
\hspace{1em}MoEMB-A3B\textsuperscript{$\dagger$} & 82.41 & 49.22 & \underline{84.99} & 47.72 & 47.62 & 81.27 & \underline{40.12} & 64.66 & 61.91 \\
\rowcolor{plmgray}\multicolumn{10}{c}{\textbf{Trained with external data}} \\
\multicolumn{10}{l}{\textbf{\textit{$\sim$2--3B active parameters}}} \\
\hspace{1em}WeMM-Emb-2B & 85.36 & 52.36 & 83.05 & 45.62 & 51.95 & 82.00 & 36.04 & 66.73 & 62.34 \\
\hspace{1em}Ovis-VL-Emb-2B & 79.03 & 48.60 & 82.43 & 46.40 & 51.38 & 81.02 & 34.57 & 64.36 & 60.49 \\
\hspace{1em}Qwen3-VL-Emb-2B & 83.80 & 54.61 & 82.45 & 47.74 & 53.78 & \textbf{83.50} & 31.88 & 67.59 & 62.54 \\
\hspace{1em}BToks-2B\textsuperscript{$\ddagger$} & 73.74 & 48.07 & 76.67 & 44.48 & 42.99 & 77.05 & 28.98 & 59.65 & 56.00 \\
\hspace{1em}UEmbed-2B (dense) & 76.83 & 47.00 & 84.81 & 46.94 & 52.83 & 82.74 & 33.12 & 64.51 & 60.61 \\
\rowcolor{plmteal}\hspace{1em}\textbf{\ours} & \textbf{90.85} & \textbf{58.21} & 82.47 & \textbf{50.08} & \textbf{59.45} & 81.59 & 33.91 & \textbf{70.80} & \textbf{65.22} \\
\multicolumn{10}{l}{\textbf{\textit{$\geq$8B active parameters}}} \\
\hspace{1em}WeMM-Emb-9B & \underline{88.90} & 55.26 & 83.82 & 46.38 & -- & \underline{83.27} & \textbf{40.37} & -- & -- \\
\hspace{1em}Ovis-VL-Emb-9B & 83.63 & 49.66 & \textbf{87.78} & 47.30 & 52.19 & 82.25 & 38.95 & 66.47 & 63.11 \\
\hspace{1em}Qwen3-VL-Emb-8B & 87.00 & \underline{56.14} & 83.65 & \underline{49.17} & \underline{57.44} & 82.89 & 32.59 & \underline{69.45} & \underline{64.13} \\
\midrule
\rowcolor{plmgray}\multicolumn{10}{c}{\textbf{Embedders from the official leaderboard (reference)}} \\
\rowcolor{plmgray}\hspace{1em}Qwen3-Emb-8B & 90.43 & 58.57 & 87.52 & 51.56 & 69.44 & 88.58 & 34.83 & 75.23 & 68.71 \\
\rowcolor{plmgray}\hspace{1em}ingot-8b-r3 & 90.41 & 58.47 & 93.79 & 50.93 & 70.00 & 89.32 & 36.96 & 75.98 & 69.98 \\
\rowcolor{plmgray}\hspace{1em}Gemini-Emb-001 & 90.05 & 59.39 & 87.70 & 48.59 & 64.35 & 85.29 & 38.28 & 73.30 & 67.67 \\
\rowcolor{plmgray}\hspace{1em}Seed1.6-Emb\textsuperscript{$\S$} & 92.42 & 59.22 & 85.07 & 50.28 & 64.90 & 86.87 & 37.10 & 74.07 & 67.98 \\
\rowcolor{plmgray}\hspace{1em}jina-v5-omni-small\textsuperscript{$\S$} & 90.75 & 54.69 & 84.95 & 49.38 & 60.07 & 88.13 & 31.77 & 71.78 & 65.68 \\
\rowcolor{plmgray}\hspace{1em}jasper-en-VL-v1\textsuperscript{$\S$} & 90.27 & 60.52 & 88.14 & 50.00 & 56.05 & 84.37 & 37.19 & 71.41 & 66.65 \\
\rowcolor{plmgray}\hspace{1em}e5-omni-3B\textsuperscript{$\S$} & 67.88 & 45.87 & 75.65 & 45.55 & 51.19 & 75.88 & 24.72 & 59.70 & 55.25 \\
\bottomrule
\end{tabular}}
\end{table*}

\begin{table*}[t]
\centering
\footnotesize
\caption{\textbf{MRMR subtasks, all model sizes.} The rows of \cref{tab:mrmr} plus larger models, grouped by training data and active parameters; metrics as in \cref{tab:mrmr}. Protocol: Sec.~\ref{sec:supp_protocol}. Avg: mean of the 11 subtasks. Bold: best; underline: second best.}
\label{tab:supp_mrmr}
\setlength{\tabcolsep}{4pt}
\resizebox{\ifdim\width>\textwidth\textwidth\else\width\fi}{!}{%
\begin{tabular}{lcccccccccccc}
\toprule
\multirow{2}{*}{\textbf{Model}} & \multicolumn{4}{c}{\textbf{Knowledge}} & \multicolumn{4}{c}{\textbf{Theorem}} & \multicolumn{3}{c}{\textbf{Contradiction}} & \multirow{2}{*}{\textbf{Avg}} \\
\cmidrule(lr){2-5}\cmidrule(lr){6-9}\cmidrule(lr){10-12}
 & Art & Med. & Sci. & Hum. & Math & Phys. & Eng. & Bus. & Neg. & Design & Traffic & \\
\midrule
\rowcolor{plmgray}\multicolumn{13}{c}{\textbf{Trained only on public MMEB training data}} \\
\multicolumn{13}{l}{\textbf{\textit{$\sim$2--3B active parameters}}} \\
\hspace{1em}RIME-2B & 63.51 & 49.68 & 62.95 & 55.05 & 23.52 & 31.97 & 28.42 & 43.71 & 10.50 & 50.47 & 36.20 & 41.45 \\
\hspace{1em}PLUME-2B & 69.92 & 47.70 & 63.65 & 56.69 & 18.63 & 30.27 & 27.69 & 44.53 & 9.50 & 43.21 & 27.53 & 39.94 \\
\hspace{1em}UME-R1-2B & 70.85 & 48.88 & 60.60 & 57.82 & 21.34 & 31.45 & 27.19 & 47.01 & \underline{11.50} & 33.67 & 30.06 & 40.03 \\
\hspace{1em}VLM2Vec-V2-2B & 53.10 & 28.88 & 43.37 & 39.87 & 11.71 & 22.31 & 22.48 & 43.04 & 11.00 & 8.30 & 24.97 & 28.09 \\
\hspace{1em}MoEMB-A3B\textsuperscript{$\dagger$} & 74.51 & 46.46 & 57.63 & 53.70 & 28.49 & 30.78 & 29.25 & 50.12 & 4.50 & 27.25 & 45.50 & 40.74 \\
\rowcolor{plmgray}\multicolumn{13}{c}{\textbf{Trained with external data}} \\
\multicolumn{13}{l}{\textbf{\textit{$\sim$2--3B active parameters}}} \\
\hspace{1em}WeMM-Emb-2B & 76.61 & 63.42 & 76.41 & 73.57 & 32.73 & 49.72 & 37.87 & 56.53 & 10.50 & 50.56 & 42.55 & 51.86 \\
\hspace{1em}Ovis-VL-Emb-2B & 77.98 & 62.51 & 78.51 & 78.91 & 32.77 & 46.98 & 35.49 & 55.62 & 6.00 & 39.69 & 45.52 & 50.91 \\
\hspace{1em}Qwen3-VL-Emb-2B & 75.23 & 59.84 & 74.51 & 77.73 & 30.14 & 42.61 & 34.55 & 51.86 & 7.00 & 58.23 & 44.23 & 50.54 \\
\hspace{1em}BToks-2B\textsuperscript{$\ddagger$} & 72.03 & 48.21 & 62.22 & 62.30 & 22.54 & 36.06 & 29.12 & 49.01 & \textbf{14.50} & 46.42 & 35.97 & 43.49 \\
\hspace{1em}UEmbed-2B (dense) & 61.72 & 55.93 & 68.85 & 72.20 & 26.57 & 33.36 & 31.85 & 50.79 & 6.50 & 65.89 & 44.19 & 47.08 \\
\rowcolor{plmteal}\hspace{1em}\textbf{\ours} & \textbf{84.79} & \underline{70.85} & 80.35 & \textbf{82.80} & \textbf{56.55} & \textbf{55.80} & \textbf{48.67} & \textbf{61.38} & 2.00 & \textbf{80.08} & \textbf{66.00} & \textbf{62.66} \\
\multicolumn{13}{l}{\textbf{\textit{$\geq$8B active parameters}}} \\
\hspace{1em}WeMM-Emb-9B & 80.60 & \textbf{71.98} & \textbf{80.97} & \underline{81.42} & \underline{50.47} & \underline{53.75} & \underline{44.46} & 57.78 & 9.00 & 53.93 & \underline{60.53} & \underline{58.63} \\
\hspace{1em}Ovis-VL-Emb-9B & \underline{84.03} & 70.08 & \underline{80.85} & 81.23 & 43.29 & 53.42 & 40.92 & \underline{59.48} & 5.00 & 55.00 & 60.41 & 57.61 \\
\hspace{1em}Qwen3-VL-Emb-8B & 81.43 & 58.35 & 76.87 & 78.97 & 34.06 & 44.94 & 37.85 & 56.39 & 8.50 & \underline{79.37} & 39.88 & 54.24 \\
\bottomrule
\end{tabular}}
\end{table*}

\begin{table*}[t]
\centering
\footnotesize
\caption{\textbf{Held-out world-model, VLA and fine-grained visual test sets, all model sizes} (\cref{fig:heldout} shows five of the eight models with about 2--3B active parameters). Columns and metrics: Sec.~\ref{sec:supp_protocol}. Bold: best; underline: second best.}
\label{tab:supp_heldout}
\setlength{\tabcolsep}{5pt}
\resizebox{\ifdim\width>\textwidth\textwidth\else\width\fi}{!}{%
\begin{tabular}{lccccccc}
\toprule
\textbf{Model} & \textbf{Track} & \textbf{Masklet} & \textbf{Interv.} & \textbf{Landmark} & \textbf{Code render} & \textbf{Spatial T2I} & \textbf{Robot} \\
\midrule
\rowcolor{plmgray}\multicolumn{8}{c}{\textbf{Trained only on public MMEB training data}} \\
\multicolumn{8}{l}{\textbf{\textit{$\sim$2--3B active parameters}}} \\
\hspace{1em}VLM2Vec-V2-2B & 35.80 & 58.77 & 20.38 & 77.14 & 81.61 & 15.42 & 16.91 \\
\hspace{1em}MoEMB-A3B\textsuperscript{$\dagger$} & 44.60 & 68.25 & \underline{22.04} & 89.24 & 96.74 & 23.36 & 30.62 \\
\rowcolor{plmgray}\multicolumn{8}{c}{\textbf{Trained with external data}} \\
\multicolumn{8}{l}{\textbf{\textit{$\sim$2--3B active parameters}}} \\
\hspace{1em}WeMM-Emb-2B & 44.13 & 72.99 & 21.52 & 86.54 & 77.97 & 22.43 & 21.79 \\
\hspace{1em}Ovis-VL-Emb-2B & 39.67 & 74.88 & 20.52 & 88.14 & 93.30 & 18.69 & 27.98 \\
\hspace{1em}Qwen3-VL-Emb-2B & \underline{49.18} & 73.70 & 20.92 & 91.30 & 89.27 & 22.90 & 23.71 \\
\hspace{1em}BToks-2B\textsuperscript{$\ddagger$} & 34.39 & 61.85 & 20.98 & 91.27 & 87.93 & 18.69 & 22.28 \\
\hspace{1em}UEmbed-2B (dense) & 34.86 & 67.30 & 20.88 & 86.10 & 89.66 & 21.50 & 24.17 \\
\rowcolor{plmteal}\hspace{1em}\textbf{\ours} & \textbf{81.57} & \textbf{81.28} & \textbf{63.46} & \textbf{98.33} & \textbf{97.70} & \textbf{34.11} & \textbf{61.59} \\
\multicolumn{8}{l}{\textbf{\textit{$\geq$8B active parameters}}} \\
\hspace{1em}WeMM-Emb-9B & 46.95 & \underline{78.20} & 20.30 & 91.77 & 91.95 & \underline{23.83} & 34.75 \\
\hspace{1em}Ovis-VL-Emb-9B & 41.55 & 74.41 & 21.08 & \underline{93.84} & \underline{97.51} & 20.56 & \underline{35.36} \\
\hspace{1em}Qwen3-VL-Emb-8B & 43.54 & 71.80 & 21.56 & 90.17 & 96.93 & 22.90 & 28.64 \\
\bottomrule
\end{tabular}}
\end{table*}

\textbf{Seven-suite average.}
On the tasks each model covers, \ours has a higher seven-suite average than each of the three 8--9B embedders
evaluated on every suite (Tab.~\ref{tab:supp_overview}):
63.99 against 62.96 for WeMM-Emb-9B and 63.93 against 62.47 for Ovis-VL-Emb-9B.
Qwen3-VL-Emb-8B, which covers every task, also stays below.

\textbf{MMEB-V3 text.}
\ours has the best average of all models and leads four of the seven text categories (NanoBEIR, R2MED,
InfoSearch and LongEmbed~\citep{zhu2024longembed}), with the largest margin on R2MED (Tab.~\ref{tab:supp_mmeb_v3}).

\textbf{MTEB(eng,~v2).}
Among the models we evaluate, \ours leads both means and four of the seven task types
(Tab.~\ref{tab:supp_mteb}).
On the 40 tasks WeMM-Emb-9B covers, it also has the higher mean (71.46 against 69.89;
Tab.~\ref{tab:supp_overview}).

\textbf{MRMR.}
\ours has the best average of all models and leads all four Theorem subtasks (Tab.~\ref{tab:supp_mrmr}).

\textbf{Held-out test sets.}
The three larger embedders stay below \ours on all seven held-out test sets,
with the widest gaps on track retrieval, object interventions and robot-episode retrieval (Tab.~\ref{tab:supp_heldout}).

\textbf{Model size.}
Fig.~\ref{fig:scaling} and Tab.~\ref{tab:scaling} give the model-size results of Sec.~\ref{sec:scaling} for all four backbones.



\section{Evaluation Protocol Details}
\label{sec:supp_protocol}

\textbf{Baselines.}
We include only models with a public paper or a released checkpoint.
Of the baselines with about 2--3B active parameters, ReLoop-UME~\citep{wang2026reloopume},
UMER~\citep{chen2026umer}, DME-Small (DME-2B in \citet{chen2026dme}) and Wianmu-3B and Eddy-VL-Emb-v2~\citep{tigerlab2026mmebleaderboard} appear only in Tab.~\ref{tab:supp_mmeb_v2} and, except ReLoop-UME,
Tab.~\ref{tab:mmeb_v2}; models with 4B or more active parameters appear in Sec.~\ref{sec:supp_results}.
Except for the shaded block of Tab.~\ref{tab:supp_mteb}, we compute every baseline number not marked
self-reported (\textsuperscript{S}), official (\textsuperscript{O}) or paper-reported (\textsuperscript{P}) with our
code.

\textbf{Table marks.}
\textsuperscript{$\ast$}: mean over the completed tasks (MMEB-V2: 76 of 78; MTEB: 40 of 41 for WeMM-Emb-9B; RTEB:
16 of 17 for Ovis-VL-Emb-9B; MMEB-V3 GUI: the four single-screenshot tasks).
\textsuperscript{$\ddagger$}: released BToks checkpoint, trained on more data than BToks-2B (paper).
\textsuperscript{$\circ$}: earlier version of the two page-level OOD tasks of MMEB-V2, not ranked.
\textsuperscript{$\diamond$}: Act.\ includes a separate reasoning model.
\textsuperscript{$\P$}: runs decoder layers 17--26 four times.
\textsuperscript{$\S$}: multimodal.

\textbf{MoEMB-A3B.}
We train MoEMB-A3B on the \ours backbone and the 24 public MMEB training tasks (2.39M samples) of
\citet{cui2026moemb} for two epochs at a learning rate of $5{\times}10^{-5}$.
We evaluate it (\textsuperscript{$\dagger$}) with 8 frames per video and generic instructions, except on the decision
benchmarks, where all models use the same instructions.

\textbf{Inputs and instructions.}
\ours uses the template and image resizing of training (Sec.~\ref{sec:supp_impl}) and the fixed instruction of the
matching training task.
Baselines other than MoEMB-A3B use their own encoding recipes and, on MTEB(eng,~v2), RTEB and MVEB (run with
mteb 2.x~\citep{mteb}), mteb's stored prompts.

\textbf{MMEB-V2.}
We follow the leaderboard protocol and query counts~\citep{tigerlab2026mmebleaderboard}.
Image and video tasks use hit@1; visual-document tasks use the linear-gain nDCG@5 of
VLM2Vec~\citep{meng2025vlm2vecv2}, ranking over the whole corpus on MMLongBench-doc/page and ViDoSeek-doc/page.
Averages are unweighted means.

\textbf{MMEB-V2 video tasks.}
For \ours and MoEMB-A3B, we depart from the leaderboard as follows.
On MomentSeeker, we score queries with several positives against the last listed positive and encode image-and-text
queries by their text alone.
On Video-MME, options whose text is identical without the letter share one candidate.
On NExTQA, candidates keep their letter prefix, as in the code of Qwen3-VL-Emb~\citep{li2026qwen3vlembedding}.
For \ours, we remove the last-frame padding of videos shorter than 64 frames and use the training pixel limit per frame.

\textbf{MMEB-V3.}
We run the official scoring code~\citep{mmebv3} for all models except UEmbed-2B, Ovis-Omni-Emb-3B, e5-omni-3B and
Omni-Embed-Nemotron-3B, whose cells come from the MMEB-V3 leaderboard (\textsuperscript{S}/\textsuperscript{O}).
We cap text at 8,192 tokens and process GUI items with the official image preprocessing of each encoder.
As the self-reported WeMM-Emb results use code modified on 76 tasks, we re-run WeMM-Emb-2B and 9B with the official code.

\textbf{MTEB(eng,~v2), RTEB and MVEB.}
For e5-omni-3B, we use its official MTEB(eng,~v2) result.
On RTEB~\citep{liu2025rteb}, we report nDCG@10 on its 17 public tasks and include SWE-bench code retrieval, which the
official leaderboard does not score.
On MVEB, the 19-task text+video benchmark~\citep{elassadi2026mveb}, we take official leaderboard numbers for
Qwen3-VL-Emb, UME-R1-2B, VLM2Vec-V2-2B, e5-omni-3B and Omni-Embed-Nemotron-3B.

\textbf{MRMR.}
We follow the protocol of the MRMR paper~\citep{zhang2025mrmr}: nDCG@10 (Negation: 4-way hit@1) and the unweighted
average over the 11 subtasks.
On queries and candidates alike, UME-R1-2B and RIME-2B generate up to 8,192 and 4,096 reasoning tokens,
respectively, and PLUME-2B runs eight latent reasoning steps.

\textbf{Decision benchmarks.}
We score each question as retrieval of the correct option, with hit@1 as accuracy (Tab.~\ref{tab:mcq}).
The query shows the question with its options; each candidate is one option (letter and text; bare labels on
JEVBench, ImaJEV-Bench and NaturalBench; no letter on TempCompass).
All models use the instructions of the matching \method{} training tasks.
We use JEVBench~\citep{standhartinger2026jevbench} (72 original and 111 hard items),
ImaJEV-Bench~\citep{garg2026imajevbench} (173 development items), MMLU~\citep{hendrycks2021mmlu} (14,042 questions),
MMMU~\citep{yue2024mmmu} (10,337 of 11,400 validation and test questions, multiple choice with text options),
Video-MMMU~\citep{hu2025videommmu} (900 questions; the 21 open-ended ones count as wrong),
NaturalBench~\citep{li2024naturalbench} (5,800 yes/no items), TempCompass~\citep{liu2024tempcompass} (1,580 questions)
and MMLU-Pro~\citep{wang2024mmlupro} (12,032 questions).
We macro-average over subjects and tracks, except on MMLU-Pro (micro accuracy).
On MMMU-Pro~\citep{yue2024mmmupro}, we average the standard (10 options) and vision settings, each over the 1,664 of
1,730 questions that do not refer only to image placeholders.
We sample 8 frames on Video-MMMU and TempCompass (BToks-2B: 4 on TempCompass).

\textbf{Held-out test sets.}
All seven columns of Fig.~\ref{fig:heldout} and Tab.~\ref{tab:supp_heldout} are retrieval tasks.
Track (referring video-object tracks), Masklet (video masklet captions) and Interv.\ (composed retrieval of object
interventions) use accuracy@1 within each query's candidate group; Landmark (landmark images), Code render
(code-to-rendering) and Spatial T2I (2D spatial-relation text-to-image) use hit@1; Robot is the mean nDCG@10 over
four robot-episode tasks (instruction-to-trajectory, trajectory-to-instruction, cross-view and goal-image).
BToks-2B samples 4 frames per video, its official setting.

\Needspace{6\baselineskip}
\section{Training Data Details}
\label{sec:supp_data}

\begin{table}[t]
\centering
\footnotesize
\setlength{\tabcolsep}{2pt}
\renewcommand{\arraystretch}{1.05}
\caption{\textbf{Task families by input modality.} Cells: share of all training samples (\%) per task family and input modality; --: no training samples. Image includes the public MMEB training data; multiple choice includes the decision tasks.}
\label{tab:data_tasks}
\begin{tabular*}{\linewidth}{@{\extracolsep{\fill}}lrrrrrrr@{}}
\toprule
\textbf{Task family} & \textbf{Text} & \textbf{Image} & \textbf{Video} & \textbf{VisDoc} & \textbf{GUI} & \textbf{All} & \textbf{Tasks} \\
\midrule
Retrieval & 25.02 & 19.64 & 6.74 & 3.49 & -- & 54.89 & 165 \\
Classification & 3.73 & 5.47 & 3.58 & -- & -- & 12.78 & 48 \\
QA & -- & 5.19 & 2.64 & -- & -- & 7.83 & 25 \\
Multiple choice & 2.96 & 0.80 & 3.79 & -- & -- & 7.54 & 50 \\
Grounding & -- & 1.98 & -- & -- & 0.93 & 2.91 & 10 \\
Composed/moment retrieval & -- & 1.92 & 1.60 & -- & -- & 3.52 & 11 \\
Clustering/STS/symmetric retrieval & 4.28 & -- & -- & -- & -- & 4.28 & 18 \\
Agent/GUI/tool/VLA & 3.11 & 0.04 & 1.23 & -- & 1.88 & 6.26 & 34 \\
\midrule
\textbf{All} & 39.10 & 35.03 & 19.58 & 3.49 & 2.81 & 100.00 & 361 \\
Tasks & 160 & 119 & 60 & 6 & 16 & 361 & \\
\bottomrule
\end{tabular*}
\end{table}

All counts refer to the schedule of the 361-task mixture of Sec.~\ref{sec:data} (31.9M training samples;
Tabs.~\ref{tab:data_tasks} and~\ref{tab:data_summary}, Fig.~\ref{fig:data_sources} and Sec.~\ref{sec:supp_data_sources});
after the learning-rate restart, training replays it with six additional tasks (Sec.~\ref{sec:supp_impl}).

\textbf{Task sampling.}
A fixed schedule assigns each task a number of single-task batches proportional to its
samples times its epochs, placed at stratified random positions; within an epoch, we draw samples without
replacement.
We cap every task at 10 epochs and 3\% of the samples, and repeat small tasks related to evaluation tasks more often.

\providecolor{plmgray}{HTML}{F3F3F3}
\begin{table}[t]
\centering
\footnotesize
\setlength{\tabcolsep}{3pt}
\renewcommand{\arraystretch}{1.05}
\caption{\textbf{Training mixture by input modality (left) and by negatives (right).} Samples: training samples in the schedule of the mixture. Public MMEB training data: the 20 image training subsets released with MMEB; GUI / embodied: screenshots and robot-camera frames. Neg.: share of the training samples of a modality that come from tasks with per-sample negatives.}
\label{tab:data_summary}
\begin{tabular}[t]{@{}lrrrr@{}}
\toprule
\textbf{Modality} & \textbf{Tasks} & \begin{tabular}[b]{@{}r@{}}\textbf{Samples}\\\textbf{(M)}\end{tabular} & \begin{tabular}[b]{@{}r@{}}\textbf{\%~of}\\\textbf{samples}\end{tabular} & \begin{tabular}[b]{@{}r@{}}\textbf{Neg.}\\\textbf{(\%)}\end{tabular} \\
\midrule
Text & 160 & 12.48 & 39.10 & 90.7 \\
Image & 99 & 9.04 & 28.31 & 87.5 \\
Public MMEB training data & 20 & 2.14 & 6.71 & 78.5 \\
Video & 60 & 6.25 & 19.58 & 58.2 \\
Visual document & 6 & 1.11 & 3.49 & 100.0 \\
GUI / embodied & 16 & 0.90 & 2.81 & 98.6 \\
\midrule
Multimodal subtotal & 201 & 19.44 & 60.90 & 78.3 \\
\textbf{Total} & \textbf{361} & \textbf{31.92} & \textbf{100.00} & \textbf{83.1} \\
\bottomrule
\end{tabular}\hspace{3em}%
\begin{tabular}[t]{@{}lrrr@{}}
\toprule
\textbf{Negatives} & \textbf{Tasks} & \begin{tabular}[b]{@{}r@{}}\textbf{Samples}\\\textbf{(M)}\end{tabular} & \begin{tabular}[b]{@{}r@{}}\textbf{\%~of}\\\textbf{samples}\end{tabular} \\
\midrule
Open-set & 208 & 22.00 & 68.92 \\
\quad in-batch only & 61 & 2.87 & 9.00 \\
\quad dataset-provided & 79 & 7.99 & 25.02 \\
\quad mined & 45 & 9.00 & 28.19 \\
\quad task structure & 23 & 2.14 & 6.71 \\
Closed-set & 148 & 9.73 & 30.47 \\
\quad labels & 53 & 4.40 & 13.77 \\
\quad answers & 18 & 1.56 & 4.88 \\
\quad options & 51 & 2.46 & 7.71 \\
\quad UI elements, tools & 26 & 1.31 & 4.11 \\
Graded, no negatives & 5 & 0.19 & 0.61 \\
\bottomrule
\end{tabular}
\end{table}

\textbf{Negative groups.}
We assign every task to one group of Tab.~\ref{tab:data_summary} (Sec.~\ref{sec:negatives}) by its main negatives beyond
the in-batch ones.
For robot goal-image retrieval (task structure), the negative is the frame of the same episode and camera about 45\% of
the way from the start to the goal frame, at least three frames before it.
Of the closed-set label tasks, 36 use the other labels in the batch ($\mathcal{K}{=}\mathcal{Y}$) and 17 use a stored
wrong label per sample.
The mined group also includes the video QA and robot cross-view tasks; the seven tasks with unused mined negatives count as in-batch only.

\textbf{Negative mining.}
For the 52 largest tasks without per-sample negatives, an earlier checkpoint of our model retrieves the 32 nearest
targets of each sample within its task, excluding the positive and its near-duplicates, other items labeled as correct,
and candidates masked in training (Eq.~\ref{eq:masks}).
Following NV-Retriever~\citep{moreira2024nvretriever}, a candidate with score $v$ is eligible if
$v\le\min(v^{+}-0.15|v^{+}|,\,v^{+}-0.1)$, with $v^{+}$ the score of the positive.

\textbf{Selection of mined negatives.}
Each task group uses one of four rules (Tab.~\ref{tab:mining}).
\emph{Unjudged}: we keep the first 3 eligible candidates.
\emph{Judged}: of the first 6 eligible candidates, we keep up to 3 whose probability of a ``yes'' token (the candidate
also answers the query) is at most the group threshold for both LLM judges, Qwen3.8-27B and Gemma-4-31B-it.
The thresholds are 0.1 for captions and medical QA, 0.02 for composed image retrieval, and 0.01 for fact checking,
legal precedents, encyclopedic text and math.
\emph{Same clip} (video QA): answers to other questions about the same clip, filtered by one judge at threshold
0.002.
\emph{Other episodes} (robot cross-view retrieval): other episodes of the same dataset.
On LLM-annotated calibration sets, the judges reach an AUC of 0.862 to 0.991 per task group.

\textbf{Checking and use of mined negatives.}
LLM agents without access to the mining scores annotate kept candidates sampled from every task group.
A group passes with at least 60 checked negatives (at least 20 per task) and a Wilson upper bound of at most 15\% on
the false-negative rate; we also exclude any task with more than 3 false negatives among its 20 checked negatives.
On the 45 tasks that keep their mined negatives (Tab.~\ref{tab:mining}), we set $K_i{=}1$: each time a sample is used,
we draw one of its kept candidates uniformly at random, or a random negative if it has none.

\textbf{Instruction pools.}
A fixed hash of the sample ID selects one of the five query pools of Sec.~\ref{sec:anyprompt} (with weights
$\alpha_{\sigma,m}$) and an instruction within it.
We sample instructions for training queries only.
In total, 297 pools hold 4,086 instructions of at most 48 tokens (32 for visual documents) and serve 398 default
instructions; we keep 10 of the defaults fixed.
Training queries use the default instruction (35.5\%), a paraphrase (40.4\%), a related-task instruction (1.0\%), a
template (15.9\%), a generic instruction (4.9\%) or a fixed default instruction ($\approx$2.4\%).
We discard instructions for which Gemma-4-31B-it predicts a changed meaning with a probability of at least 0.1, and
remove further ones in a stricter second review.
We reject instructions with a character-level similarity ratio of at least 0.8, or a token Jaccard similarity of at
least 0.6, to any of the four frozen held-out paraphrases per task of the robustness test
(Sec.~\ref{sec:anyprompt_eval}).

\begin{table}[t]
\centering
\begin{minipage}[t]{0.38\textwidth}
\vspace{0pt}
\centering
\includegraphics[width=\linewidth]{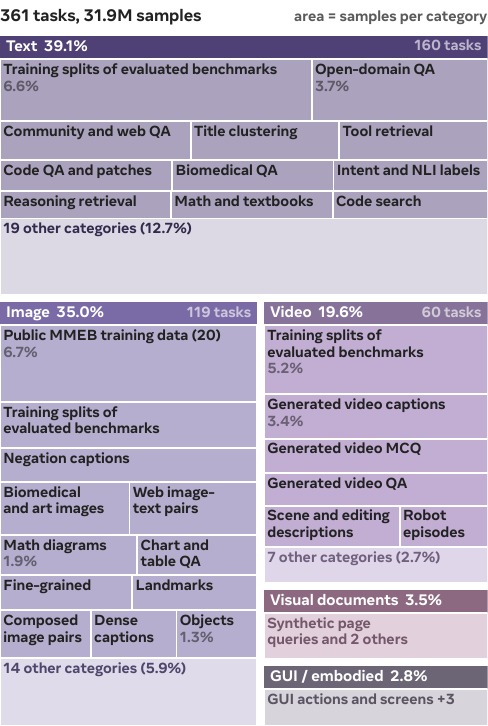}
\captionof{figure}{\textbf{Training data by category.} Tile area is proportional to the training samples of each category,
grouped by input modality; the smaller categories of a modality are merged into one tile.}
\label{fig:data_sources}
\end{minipage}\hfill
\begin{minipage}[t]{0.575\textwidth}
\vspace{0pt}
\captionsetup{aboveskip=0pt}
\centering
\footnotesize
\setlength{\tabcolsep}{2pt}
\renewcommand{\arraystretch}{1.12}
\caption{\textbf{False negatives among the mined hard negatives.} Selection: selection rule of the task group; Used: tasks whose mined negatives are used in training; FN / checked: false negatives among the checked negatives; UB: Wilson 95\% upper bound of the false-negative rate; Pass: whether UB is at most 15\% with at least 60 checked negatives (\cref{sec:supp_data}).}
\label{tab:mining}
\begin{tabular*}{\columnwidth}{@{\extracolsep{\fill}}>{\raggedright\arraybackslash}p{0.42\columnwidth}ccrrc@{}}
\toprule
\textbf{Task group} & \textbf{Selection} & \textbf{Used} & \begin{tabular}[b]{@{}r@{}}\textbf{FN /}\\\textbf{checked}\end{tabular} & \begin{tabular}[b]{@{}r@{}}\textbf{UB}\\\textbf{(\%)}\end{tabular} & \textbf{Pass} \\
\midrule
\multicolumn{6}{@{}l}{\textit{Full check}}\\
Image caption, I$\to$T & judged & 3 & 0/66 & 5.5 & yes \\
Image caption, T$\to$I & judged & 5 & 5/100 & 11.2 & yes \\
Composed image retrieval & judged & 1 & 3/64 & 12.9 & yes \\
Image instance, I$\to$I & unjudged & 2 & 1/63 & 8.5 & yes \\
Image knowledge base & unjudged & 4 & 1/80 & 6.8 & yes \\
Fact, legal, encyclopedic, math & judged & 4 & 0/80 & 4.6 & yes \\
Biomedical, encyclopedic text & unjudged & 3 & 0/66 & 5.5 & yes \\
Code$^{a}$ & unjudged & 5 & 10/120 & 14.7 & yes \\
Text-to-SQL & unjudged & 3 & 0/66 & 5.5 & yes \\
Visual document & unjudged & 6 & 4/120 & 8.3 & yes \\
Video QA (same-clip answers) & same clip & 3 & 1/66 & 8.1 & yes \\
Video caption, T$\to$V$^{b}$ & unjudged & 2 & 7/128 & 10.9 & yes \\
Video caption, V$\to$T & unjudged & 0 & 27/66 & 52.9 & no \\
Robot episodes, cross-view & other episodes & 1 & 0/61 & 5.9 & yes \\
Robot episodes, instruction & other episodes & 0 & 9/62 & 25.3 & no \\
\midrule
\multicolumn{6}{@{}l}{\textit{Pilot check}}\\
Image captions, I$\to$T & judged & 1 & 0/64 & 5.7 & yes \\
Medical dialogue QA & judged & 1 & 2/64 & 10.7 & yes \\
Long-answer video QA & same clip & 1 & 0/62 & 5.8 & yes \\
\midrule
\textbf{Used in training} & & \textbf{45} & & & \\
\bottomrule
\multicolumn{6}{@{}p{\columnwidth}@{}}{\scriptsize $^{a}$Excluded: one code-QA task (4/20). $^{b}$Two rounds, 5/64 and 7/128; the row gives the second.}\\
\end{tabular*}
\end{minipage}

\end{table}
\textbf{Listwise queries.}
We split nine multiple-choice datasets into a task with the options in the query ($\mathcal{K}{=}\mathcal{A}$) and a task
without them, with the wrong options as negatives.
The 19 decision tasks use listwise queries only.

\providecolor{plmgray}{HTML}{F3F3F3}
\section{Training Data by Category}\label{sec:supp_data_sources}
\cref{tab:supp_data_sources} lists the 361 training tasks by data category. A task is one dataset, or part of one, with its own instructions and loss settings; a category holds the tasks of one modality and family with the same data and task type. Training splits of evaluated benchmarks form one category per modality and family, task types of the held-out test sets (\cref{tab:supp_heldout}) keep their own rows, and the 20 public MMEB training tasks form one row. Q$\to$T: query--target modalities (T text, I image, V video, VisDoc document page; IT, VT: image or video with text). Samples: training samples in the schedule. Share: percentage of all training samples. Epochs: samples seen divided by task size (range over the row). Negatives: groups of \cref{sec:supp_data} (dataset: dataset-provided; structure: task structure; graded: CoSENT loss without negatives).

{\scriptsize
\setlength{\tabcolsep}{3.3pt}
\renewcommand{\arraystretch}{0.97}
\setlength{\LTcapwidth}{\textwidth}
\begin{longtable}{@{}>{\raggedright\arraybackslash}p{2.1in}r>{\raggedright\arraybackslash}p{0.75in}rrl>{\raggedright\arraybackslash}p{1.4in}@{}}
\caption{\textbf{Training data by category.} Rows group the tasks of one input modality and task family by data category, and \cref{sec:supp_data_sources} defines the columns. \textsuperscript{$\dagger$}Includes tasks derived in part from datasets that their creators have since withdrawn.}
\label{tab:supp_data_sources}\\
\toprule
\textbf{Category} & \textbf{Tasks} & \textbf{Q$\to$T} & \textbf{Samples (K)} & \textbf{Share (\%)} & \textbf{Epochs} & \textbf{Negatives} \\
\midrule
\endfirsthead
\multicolumn{7}{@{}l}{\textit{\Cref{tab:supp_data_sources} (continued)}}\\
\toprule
\textbf{Category} & \textbf{Tasks} & \textbf{Q$\to$T} & \textbf{Samples (K)} & \textbf{Share (\%)} & \textbf{Epochs} & \textbf{Negatives} \\
\midrule
\endhead
\midrule
\multicolumn{7}{r@{}}{\textit{continued on the next page}}\\
\endfoot
\midrule
\textbf{Total} & 361 & & 31,922.7 & 100.00 & & \\
\multicolumn{7}{@{}l}{Totals: 361 tasks and 31,922,688 training samples in the schedule; the 361 tasks hold 40,468,295 samples.}\\
\bottomrule
\endlastfoot
\rowcolor{plmgray}[0pt][0pt]\multicolumn{7}{@{}l@{}}{\textbf{Text}: 160 tasks, 12,483,072 samples (39.10\%)}\\*
\multicolumn{7}{@{}l@{}}{\hspace{0.5em}\textit{Retrieval}: 92 tasks, 25.02\%}\\*
\setlength{\leftskip}{1em}Training splits of evaluated benchmarks & 18 & T$\to$T & 1,507.8 & 4.72 & 0.78--9.82 & dataset, in-batch \\
\setlength{\leftskip}{1em}Open-domain and synthetic QA over encyclopedic text & 7 & T$\to$T & 1,181.2 & 3.70 & 0.54--1.20 & dataset, mined, in-batch \\
\setlength{\leftskip}{1em}Community and web QA & 8 & T$\to$T & 807.4 & 2.53 & 0.09--1.98 & dataset \\
\setlength{\leftskip}{1em}Code QA, documentation and issue-to-patch & 7 & T$\to$T & 580.1 & 1.82 & 1.00--2.72 & in-batch, dataset, mined \\
\setlength{\leftskip}{1em}Biomedical QA, abstracts and medical dialogue & 7 & T$\to$T & 543.2 & 1.70 & 0.85--9.96 & mined, in-batch, dataset \\
\setlength{\leftskip}{1em}Reasoning-intensive and instruction-following synthetic retrieval & 5 & T$\to$T & 504.3 & 1.58 & 1.00--4.91 & dataset \\
\setlength{\leftskip}{1em}Math solutions and textbook knowledge & 6 & T$\to$T & 476.2 & 1.49 & 0.99--10.00 & dataset, mined \\
\setlength{\leftskip}{1em}Code search (text to code) & 8 & T$\to$T & 456.2 & 1.43 & 0.41--0.97 & mined, in-batch \\
\setlength{\leftskip}{1em}Product search and QA & 2 & T$\to$T & 369.7 & 1.16 & 0.12--1.00 & dataset \\
\setlength{\leftskip}{1em}Text-to-SQL and schema retrieval & 4 & T$\to$T & 351.2 & 1.10 & 0.70--0.86 & mined, in-batch \\
\setlength{\leftskip}{1em}Fact verification and scientific evidence & 4 & T$\to$T & 325.6 & 1.02 & 0.77--5.15 & mined, dataset, in-batch \\
\setlength{\leftskip}{1em}Conversational memory recall & 3 & T$\to$T & 283.1 & 0.89 & 1.00--1.20 & dataset \\
\setlength{\leftskip}{1em}Legal, government and financial documents & 5 & T$\to$T & 247.8 & 0.78 & 0.60--6.96 & mined, dataset, in-batch \\
\setlength{\leftskip}{1em}Multilingual retrieval & 2 & T$\to$T & 193.5 & 0.61 & 0.98--2.50 & dataset, in-batch \\
\setlength{\leftskip}{1em}Long-document retrieval\textsuperscript{$\dagger$} & 2 & T$\to$T & 76.8 & 0.24 & 2.52--2.89 & dataset \\
\setlength{\leftskip}{1em}How-to articles & 2 & T$\to$T & 47.6 & 0.15 & 0.19 & dataset \\
\setlength{\leftskip}{1em}Argument retrieval & 2 & T$\to$T & 35.8 & 0.11 & 1.27--1.93 & dataset \\
\multicolumn{7}{@{}l@{}}{\hspace{0.5em}\textit{Classification}: 12 tasks, 3.73\%}\\*
\setlength{\leftskip}{1em}Intent, duplicate-question and NLI labels & 3 & T$\to$T & 518.7 & 1.62 & 0.92--1.14 & dataset, closed-set \\
\setlength{\leftskip}{1em}Training splits of evaluated benchmarks & 3 & T$\to$T & 300.5 & 0.94 & 1.18--4.00 & closed-set \\
\setlength{\leftskip}{1em}Review sentiment and emotion\textsuperscript{$\dagger$} & 3 & T$\to$T & 237.6 & 0.74 & 0.51 & closed-set \\
\setlength{\leftskip}{1em}Social-media sentiment & 3 & T$\to$T & 135.2 & 0.42 & 1.17--1.18 & closed-set \\
\multicolumn{7}{@{}l@{}}{\hspace{0.5em}\textit{Multiple choice}: 18 tasks, 2.96\%}\\*
\setlength{\leftskip}{1em}Legal holding selection & 6 & T$\to$T & 270.3 & 0.85 & 2.67--6.76 & closed-set \\
\setlength{\leftskip}{1em}NLI, answerability and yes/no decisions & 4 & T$\to$T & 259.1 & 0.81 & 0.98--1.00 & closed-set \\
\setlength{\leftskip}{1em}Intent, sentiment and paraphrase decisions\textsuperscript{$\dagger$} & 5 & T$\to$T & 215.6 & 0.68 & 0.96--1.00 & closed-set \\
\setlength{\leftskip}{1em}Rule-following and logical-entailment decisions & 2 & T$\to$T & 171.0 & 0.54 & 0.99--1.00 & closed-set \\
\setlength{\leftskip}{1em}Training splits of evaluated benchmarks & 1 & T$\to$T & 29.2 & 0.09 & 0.99 & closed-set \\
\multicolumn{7}{@{}l@{}}{\hspace{0.5em}\textit{Clustering/STS/symmetric retrieval}: 18 tasks, 4.28\%}\\*
\setlength{\leftskip}{1em}Forum and QA-site title clustering & 6 & T$\to$T & 628.2 & 1.97 & 0.37--0.38 & closed-set \\
\setlength{\leftskip}{1em}Duplicate-question, paraphrase and negation pairs & 4 & T$\to$T & 330.2 & 1.03 & 0.16--6.50 & dataset \\
\setlength{\leftskip}{1em}Scientific-abstract and long-context pairs & 2 & T$\to$T & 174.6 & 0.55 & 0.66 & dataset \\
\setlength{\leftskip}{1em}Graded and multilingual STS & 3 & T$\to$T & 169.5 & 0.53 & 0.51--2.96 & graded \\
\setlength{\leftskip}{1em}Training splits of evaluated benchmarks & 3 & T$\to$T & 62.5 & 0.20 & 2.07--7.89 & dataset, graded \\
\multicolumn{7}{@{}l@{}}{\hspace{0.5em}\textit{Agent/GUI/tool/VLA}: 20 tasks, 3.11\%}\\*
\setlength{\leftskip}{1em}Tool retrieval from function-calling corpora & 13 & T$\to$T & 627.2 & 1.96 & 0.80--2.36 & closed-set, in-batch \\
\setlength{\leftskip}{1em}Training splits of evaluated benchmarks & 2 & T$\to$T & 196.6 & 0.62 & 1.18--4.97 & closed-set \\
\setlength{\leftskip}{1em}Agent trajectories, plans and shopping instructions & 5 & T$\to$T & 169.5 & 0.53 & 0.97--1.00 & closed-set \\
\rowcolor{plmgray}[0pt][0pt]\multicolumn{7}{@{}l@{}}{\textbf{Image}: 99 tasks, 9,038,848 samples (28.31\%)}\\*
\multicolumn{7}{@{}l@{}}{\hspace{0.5em}\textit{Retrieval}: 39 tasks, 16.15\%}\\*
\setlength{\leftskip}{1em}Negation and absence captions & 5 & I$\to$T, T$\to$I & 943.1 & 2.95 & 0.81--4.83 & dataset \\
\setlength{\leftskip}{1em}Biomedical-figure and museum-art knowledge bases & 3 & T$\to$I, IT$\to$T & 743.9 & 2.33 & 1.00--1.32 & mined, dataset \\
\setlength{\leftskip}{1em}Web image-text pairs with model-generated captions\textsuperscript{$\dagger$} & 2 & T$\to$I, I$\to$T & 733.7 & 2.30 & 0.60 & mined \\
\setlength{\leftskip}{1em}Math diagrams and theorems & 2 & I$\to$T, T$\to$I & 600.6 & 1.88 & 1.00--2.16 & mined, dataset \\
\setlength{\leftskip}{1em}Landmark instance retrieval & 1 & I$\to$I & 474.6 & 1.49 & 0.86 & mined \\
\setlength{\leftskip}{1em}Dense, narrative and scene-text captions & 6 & T$\to$I, I$\to$T & 446.5 & 1.40 & 0.60--0.64 & mined, in-batch \\
\setlength{\leftskip}{1em}Scientific, patent, chart and regulatory figures & 5 & I$\to$T, T$\to$I & 271.9 & 0.85 & 0.60--9.66 & in-batch, dataset \\
\setlength{\leftskip}{1em}Code-rendering pairs (web pages, figures) & 1 & I$\to$T & 248.8 & 0.78 & 1.11 & mined \\
\setlength{\leftskip}{1em}Product, garment, multi-view and cross-view instances & 6 & I$\to$I & 194.6 & 0.61 & 0.60--0.61 & dataset, mined, in-batch \\
\setlength{\leftskip}{1em}Visual entailment and image-pair reasoning & 2 & I$\to$T, T$\to$I & 193.5 & 0.61 & 0.61--0.96 & dataset \\
\setlength{\leftskip}{1em}Entity-centric and science knowledge retrieval & 3 & IT$\to$T & 141.3 & 0.44 & 0.99--2.00 & dataset \\
\setlength{\leftskip}{1em}Training splits of evaluated benchmarks & 2 & T$\to$I, IT$\to$I & 139.8 & 0.44 & 1.99--2.98 & mined, dataset \\
\setlength{\leftskip}{1em}Spatial-relation text-to-image retrieval & 1 & T$\to$I & 24.6 & 0.08 & 3.26 & in-batch \\
\multicolumn{7}{@{}l@{}}{\hspace{0.5em}\textit{Classification}: 21 tasks, 4.21\%}\\*
\setlength{\leftskip}{1em}Fine-grained species, vehicles, food, pets and flowers & 7 & I$\to$T & 502.3 & 1.57 & 0.45--0.75 & closed-set \\
\setlength{\leftskip}{1em}Large-vocabulary and multi-domain objects & 4 & I$\to$T & 420.9 & 1.32 & 0.60--0.63 & closed-set \\
\setlength{\leftskip}{1em}Training splits of evaluated benchmarks & 3 & I$\to$T & 287.2 & 0.90 & 0.81--2.10 & closed-set \\
\setlength{\leftskip}{1em}Geolocation and remote sensing & 4 & I$\to$T & 119.3 & 0.37 & 0.60--0.80 & closed-set \\
\setlength{\leftskip}{1em}Traffic signs, textures and facial expressions & 3 & I$\to$T & 15.9 & 0.05 & 0.61--0.68 & closed-set \\
\multicolumn{7}{@{}l@{}}{\hspace{0.5em}\textit{QA}: 13 tasks, 4.00\%}\\*
\setlength{\leftskip}{1em}Training splits of evaluated benchmarks & 3 & IT$\to$T & 539.1 & 1.69 & 0.56--1.58 & closed-set \\
\setlength{\leftskip}{1em}Chart, plot, map and table QA & 6 & IT$\to$T & 523.8 & 1.64 & 0.60--0.98 & closed-set, in-batch \\
\setlength{\leftskip}{1em}General, OCR and screen VQA & 4 & IT$\to$T & 215.0 & 0.67 & 0.44--0.60 & closed-set \\
\multicolumn{7}{@{}l@{}}{\hspace{0.5em}\textit{Multiple choice}: 19 tasks, 0.80\%}\\*
\setlength{\leftskip}{1em}Unanswerable, table, entailment and spatial decisions & 4 & IT$\to$T & 143.4 & 0.45 & 0.98--2.00 & closed-set \\
\setlength{\leftskip}{1em}Training splits of evaluated benchmarks & 6 & IT$\to$T & 81.9 & 0.26 & 0.84--1.39 & closed-set \\
\setlength{\leftskip}{1em}Icon, diagram and textbook multiple choice & 9 & IT$\to$T & 29.7 & 0.09 & 0.57--0.94 & closed-set \\
\multicolumn{7}{@{}l@{}}{\hspace{0.5em}\textit{Grounding}: 3 tasks, 1.34\%}\\*
\setlength{\leftskip}{1em}Region-description grounding & 1 & IT$\to$I & 224.3 & 0.70 & 0.68 & structure \\
\setlength{\leftskip}{1em}Training splits of evaluated benchmarks & 2 & IT$\to$I & 203.8 & 0.64 & 0.73 & structure, closed-set \\
\multicolumn{7}{@{}l@{}}{\hspace{0.5em}\textit{Composed/moment retrieval}: 3 tasks, 1.77\%}\\*
\setlength{\leftskip}{1em}Synthetic composed image pairs & 1 & IT$\to$I & 474.1 & 1.49 & 0.20 & mined \\
\setlength{\leftskip}{1em}Object-intervention composed retrieval & 1 & IT$\to$I & 53.2 & 0.17 & 1.77 & structure \\
\setlength{\leftskip}{1em}Training splits of evaluated benchmarks & 1 & IT$\to$I & 36.4 & 0.11 & 2.67 & in-batch \\
\multicolumn{7}{@{}l@{}}{\hspace{0.5em}\textit{Agent/GUI/tool/VLA}: 1 task, 0.04\%}\\*
\setlength{\leftskip}{1em}Mobile-screen summaries & 1 & T$\to$I & 11.8 & 0.04 & 0.65 & in-batch \\
\rowcolor{plmgray}[0pt][0pt]\multicolumn{7}{@{}l@{}}{\textbf{Public MMEB training data (image)}: 20 tasks, 2,142,208 samples (6.71\%)}\\*
\setlength{\leftskip}{1em}Retrieval, classification, QA, grounding and composed-retrieval tasks & 20 & I$\to$T, T$\to$I, IT$\to$T, IT$\to$I, T$\to$IT, I$\to$I & 2,142.2 & 6.71 & 1.76--4.28 & mined, closed-set, structure, dataset, in-batch \\
\rowcolor{plmgray}[0pt][0pt]\multicolumn{7}{@{}l@{}}{\textbf{Video}: 60 tasks, 6,248,960 samples (19.58\%)}\\*
\multicolumn{7}{@{}l@{}}{\hspace{0.5em}\textit{Retrieval}: 21 tasks, 6.74\%}\\*
\setlength{\leftskip}{1em}Model-generated video captions\textsuperscript{$\dagger$} & 9 & V$\to$T, T$\to$V & 1,075.2 & 3.37 & 0.22--1.47 & in-batch, mined, structure \\
\setlength{\leftskip}{1em}Scene, script, editing and egocentric descriptions & 6 & V$\to$T, T$\to$V, VT$\to$V & 609.8 & 1.91 & 0.91--1.49 & structure, mined, in-batch \\
\setlength{\leftskip}{1em}Training splits of evaluated benchmarks & 5 & T$\to$V, VT$\to$V & 352.3 & 1.10 & 2.27--9.94 & in-batch, structure \\
\setlength{\leftskip}{1em}Masklet-caption retrieval & 1 & T$\to$V & 113.7 & 0.36 & 1.19 & structure \\
\multicolumn{7}{@{}l@{}}{\hspace{0.5em}\textit{Classification}: 10 tasks, 3.58\%}\\*
\setlength{\leftskip}{1em}Training splits of evaluated benchmarks & 6 & V$\to$T & 946.2 & 2.96 & 1.05--6.23 & closed-set \\
\setlength{\leftskip}{1em}Egocentric action, emotion, topic and physics labels & 4 & V$\to$T & 195.6 & 0.61 & 0.99--2.97 & closed-set \\
\multicolumn{7}{@{}l@{}}{\hspace{0.5em}\textit{QA}: 6 tasks, 2.64\%}\\*
\setlength{\leftskip}{1em}Model-generated open-ended video QA\textsuperscript{$\dagger$} & 5 & VT$\to$T & 790.5 & 2.48 & 0.22--0.51 & mined, closed-set \\
\setlength{\leftskip}{1em}Training splits of evaluated benchmarks & 1 & VT$\to$T & 53.2 & 0.17 & 1.68 & closed-set \\
\multicolumn{7}{@{}l@{}}{\hspace{0.5em}\textit{Multiple choice}: 13 tasks, 3.79\%}\\*
\setlength{\leftskip}{1em}Model-generated video multiple choice & 3 & VT$\to$T & 837.1 & 2.62 & 1.37 & closed-set \\
\setlength{\leftskip}{1em}Physics-video and long-video reasoning multiple choice & 5 & VT$\to$T & 141.3 & 0.44 & 1.37--8.57 & closed-set \\
\setlength{\leftskip}{1em}Clip-order and playback-direction decisions & 2 & VT$\to$T & 137.2 & 0.43 & 1.37--1.38 & closed-set \\
\setlength{\leftskip}{1em}Training splits of evaluated benchmarks & 3 & VT$\to$T & 92.7 & 0.29 & 2.16--2.19 & closed-set \\
\multicolumn{7}{@{}l@{}}{\hspace{0.5em}\textit{Composed/moment retrieval}: 7 tasks, 1.60\%}\\*
\setlength{\leftskip}{1em}Composed video retrieval\textsuperscript{$\dagger$} & 1 & VT$\to$V & 231.4 & 0.72 & 1.24 & structure \\
\setlength{\leftskip}{1em}Training splits of evaluated benchmarks & 4 & VT$\to$V, T$\to$V & 227.8 & 0.71 & 2.25--9.92 & structure, in-batch \\
\setlength{\leftskip}{1em}Referring video-object tracks & 1 & VT$\to$V & 45.6 & 0.14 & 1.95 & structure \\
\setlength{\leftskip}{1em}Egocentric cross-view retrieval & 1 & VT$\to$V & 6.1 & 0.02 & 1.00 & in-batch \\
\multicolumn{7}{@{}l@{}}{\hspace{0.5em}\textit{Agent/GUI/tool/VLA}: 3 tasks, 1.23\%}\\*
\setlength{\leftskip}{1em}Robot-episode retrieval & 3 & VT$\to$V, T$\to$V, V$\to$T & 393.2 & 1.23 & 1.19--1.20 & in-batch, mined \\
\rowcolor{plmgray}[0pt][0pt]\multicolumn{7}{@{}l@{}}{\textbf{Visual document}: 6 tasks, 1,114,112 samples (3.49\%)}\\*
\multicolumn{7}{@{}l@{}}{\hspace{0.5em}\textit{Retrieval}: 6 tasks, 3.49\%}\\*
\setlength{\leftskip}{1em}Document pages with synthetic queries & 2 & T$\to$VisDoc & 506.4 & 1.59 & 1.23--1.38 & mined \\
\setlength{\leftskip}{1em}Multilingual document pages & 2 & T$\to$VisDoc & 314.4 & 0.98 & 1.00 & mined \\
\setlength{\leftskip}{1em}Training splits of evaluated benchmarks & 2 & T$\to$VisDoc & 293.4 & 0.92 & 1.20--1.24 & mined \\
\rowcolor{plmgray}[0pt][0pt]\multicolumn{7}{@{}l@{}}{\textbf{GUI and embodied images}: 16 tasks, 895,488 samples (2.81\%)}\\*
\multicolumn{7}{@{}l@{}}{\hspace{0.5em}\textit{Grounding}: 6 tasks, 0.93\%}\\*
\setlength{\leftskip}{1em}GUI element grounding (mobile, web, desktop) & 6 & IT$\to$I & 296.4 & 0.93 & 0.93--0.96 & closed-set, in-batch \\
\multicolumn{7}{@{}l@{}}{\hspace{0.5em}\textit{Agent/GUI/tool/VLA}: 10 tasks, 1.88\%}\\*
\setlength{\leftskip}{1em}Mobile and web agent actions, screens and widget captions & 7 & IT$\to$I, IT$\to$T & 421.4 & 1.32 & 0.65--0.94 & structure, closed-set \\
\setlength{\leftskip}{1em}Robot goal-image retrieval & 1 & IT$\to$I & 109.6 & 0.34 & 1.12 & structure \\
\setlength{\leftskip}{1em}Training splits of evaluated benchmarks & 2 & IT$\to$I & 68.1 & 0.21 & 0.78--2.33 & structure \\
\end{longtable}
}

\end{document}